\documentclass[11pt]{article}

\usepackage[preprint]{acl}
\usepackage{times}
\usepackage{latexsym}
\usepackage[T1]{fontenc}
\usepackage{microtype}
\usepackage{amsmath,amssymb,amsthm}
\usepackage{booktabs}
\usepackage{graphicx}
\usepackage{enumitem}
\usepackage{xurl}

\newtheorem{observation}{Diagnostic Identity}
\newtheorem{remark}{Implementation Remark}

\newcommand{\stExactTwoMPholm}{<0.001}
\newcommand{\stRelayMPholm}{<0.001}
\newcommand{\stLrKlMDelta}{{-}8.4}
\newcommand{\stLrKlMPholm}{<0.001}
\newcommand{\stEightMDelta}{{-}5.6}
\newcommand{\stEightMPholm}{=0.001}
\newcommand{\stQtfOpdMDelta}{{-}6.2}
\newcommand{\stQtfOpdMPholm}{=0.121}
\newcommand{\stQtfBudMDelta}{{+}6.2}
\newcommand{\stQtfBudMPholm}{=0.069}
\newcommand{\stBudBaseMDelta}{{+}15.8}
\newcommand{\stBudBaseMPholm}{<0.001}
\newcommand{\stBudBaseMPw}{=0.002}
\newcommand{\stBudBaseMPwH}{=0.010}
\newcommand{\stBudBaseADelta}{{+}16.7}
\newcommand{\stBudBaseAPperm}{=0.002}
\newcommand{\stBudBaseAPholm}{=0.096}
\newcommand{\stBudBaseAPw}{=0.070}
\newcommand{\stSelfBaseIDelta}{{+}2.0}

\newcommand{\stSelfBaseIPniH}{=0.021}

\newcommand{\stSelfBaseIPwNIH}{=0.033}
\newcommand{\stBudVanMDelta}{{+}2.5}
\newcommand{\stBudVanMPholm}{=0.604}
\newcommand{\stBudVanMPw}{=0.081}
\newcommand{\stBudVanADelta}{{+}14.2}
\newcommand{\stBudVanAPholm}{=0.024}
\newcommand{\stBudVanAPw}{=0.073}
\newcommand{\stAroraBudMDelta}{{+}6.4}
\newcommand{\stAroraBudMPholm}{=0.002}
\newcommand{\stTpBudMPholm}{=1.00}
\newcommand{\stSelfBudMPholm}{=1.00}
\newcommand{\stSelfBudMPw}{=0.912}
\newcommand{\stSelfNoLenMDelta}{{+}5.3}
\newcommand{\stSelfNoLenMPholm}{<0.001}
\newcommand{\stSelfNoLenMPw}{=0.052}
\newcommand{\stSelfNoLenMPwH}{=0.157}
\newcommand{\stSelfNoLenMDfW}{3.3}

\newcommand{\stSelfNoLenIPniH}{<0.001}

\newcommand{\stSelfNoLenIPwNIH}{=0.010}
\newcommand{\stBudSevBaseMDelta}{{+}23.9}
\newcommand{\stBudSevBaseIDelta}{{+}1.9}

\newcommand{\stBudSevBaseIPniH}{=0.026}

\newcommand{\stBudSevBaseIPwNI}{=0.018}
\newcommand{\stBudSevBaseIPwNIH}{=0.073}
\newcommand{\stBudSevVanMDelta}{{+}8.7}
\newcommand{\stBudSevVanMPholm}{<0.001}
\newcommand{\stBudSevVanMPw}{=0.023}
\newcommand{\stBudSevVanMPwH}{=0.091}
\newcommand{\stAroraSevMPholm}{=1.00}
\newcommand{\stTpSevMPholm}{=1.00}
\newcommand{\stFourBudMDelta}{{+}10.4}
\newcommand{\stFourStrMDelta}{{+}24.0}
\newcommand{\stFourStrMPholm}{<0.001}
\newcommand{\stFourStrIDelta}{{+}2.4}
\newcommand{\stFourStrIPperm}{=0.175}

\newcommand{\stFourStrIPniH}{=0.015}
\newcommand{\stStrOpdIDelta}{{-}6.3}
\newcommand{\stStrOpdIPperm}{=0.002}
\newcommand{\stStrOpdIPholm}{=0.090}
\newcommand{\stStrOpdIPni}{=0.946}
\newcommand{\mNRuns}{103}
\newcommand{\mTotAccH}{391.64}
\newcommand{\mTrainAccH}{76.68}
\newcommand{\mEvalAccH}{312.34}
\newcommand{\mDiagAccH}{2.62}
\newcommand{\mDriftAccH}{0.87}
\newcommand{\mDedupAccH}{2.05}
\newcommand{\mAbortAccH}{14.62}
\newcommand{\mTotInclAllAccH}{409.18}
\newcommand{\mGreedyLoopMin}{6.0}
\newcommand{\mGreedyLoopMax}{11.6}
\newcommand{\mSampLoopMax}{1.0}
\newcommand{\mStopShAcc}{13.6}
\newcommand{\mStopShAccUncl}{79.2}
\newcommand{\mFklAcc}{13.0}
\newcommand{\mFklAccUncl}{79.0}
\newcommand{\mJsdAcc}{15.4}
\newcommand{\mJsdAccUncl}{77.2}
\newcommand{\mClFiltAcc}{12.2}
\newcommand{\mClFiltAccUncl}{81.2}
\newcommand{\mBaseEightAcc}{19.4}
\newcommand{\mBaseEightAccUncl}{70.6}
\newcommand{\mLrKlAcc}{25.0}
\newcommand{\mLrKlAccUncl}{64.8}
\newcommand{\mFcExactM}{36.6}
\newcommand{\mFcRelayM}{39.0}
\newcommand{\mNoLenThreeAcc}{43.7}
\newcommand{\mNoLenThreeStd}{1.6}
\newcommand{\mOpdIfePniMin}{0.333}
\newcommand{\mClFiltIfePni}{0.377}
\newcommand{\mOpdSevEightPni}{0.015}
\newcommand{\mOpdSevFourPni}{0.030}
\newcommand{\stPureNtMPholm}{=0.655}
\newcommand{\mSelfCreSeTot}{1.53}
\newcommand{\mSelfCrePni}{=0.042}
\newcommand{\mSelfCrePniH}{=0.208}

\newcommand{\TableMainScoreboardCore}{%
\begin{table*}[t]
\centering
\scriptsize
\setlength{\tabcolsep}{1.2pt}
\renewcommand{\arraystretch}{1.01}
\begin{tabular}{@{}l c c c c c c c r r r@{}}
\toprule
\textbf{Core Method} & \textbf{T/V} & \textbf{GSM8K} & \textbf{MATH-500} & \textbf{Minerva*} & \textbf{AMC23*} & \textbf{IFEval} & \textbf{IFBench} & \textbf{Uncl} & \textbf{CAcc} & \textbf{Loop} \\
 & & \tiny{$1\text{k}/2\text{k}/4\text{k}$} & \tiny{$1\text{k}/2\text{k}/4\text{k}$} & \tiny{$1\text{k}/2\text{k}/4\text{k}$} & \tiny{$1\text{k}/2\text{k}/4\text{k}$} & \tiny{$2\text{k}/4\text{k}$} & \tiny{$2\text{k}/4\text{k}$} & \tiny{M@$2$k} & \tiny{M@$2$k} & \tiny{M@$4$k} \\
\midrule
\multicolumn{11}{l}{\textit{\textbf{Scale 1: Qwen3-0.6B} (Core controls \& 3-seed confirmation means; complete scoreboard with $\pm$1 SD in Appendix Table~\ref{tab:main_full})}} \\
Base Qwen3-0.6B & --/-- & 46.3/66.8/72.3 & 10.4/33.4/51.2 & 2.6/8.5/13.6 & 0.0/12.5/27.5 & 56.6/56.8 & 18.3/18.7 & 55.0\% & 74.2\% & 2.0\% \\
Base 0.6B NoThink & --/-- & 60.4/60.4/60.4 & 44.8/47.0/47.0 & 8.8/8.5/8.5 & \textbf{35.0}/\textbf{35.0}/35.0 & 58.0/57.9 & 18.7/18.7 & 0.0\% & 47.0\% & 1.2\% \\
Base 0.6B Forced-\texttt{</think>} & --/-- & 62.5/\textbf{73.2}/-- & 33.8/46.8/-- & 9.9/13.2/-- & 22.5/30.0/-- & \textbf{58.6}/\textbf{58.6} & \textbf{21.3}/\textbf{22.0} & 0.0\% & --- & --- \\
Exact-RKL OPD (1h, KL) & T/-- & 12.1/47.7/64.5 & 0.2/13.0/32.4 & 0.0/2.6/7.4 & 0.0/2.5/22.5 & 48.4/49.2 & 13.7/14.3 & 79.6\% & 63.7\% & 6.6\% \\
Exact-RKL OPD (2h, KL) & T/-- & 10.7/45.4/64.5 & 0.4/12.4/33.2 & 0.0/2.6/6.3 & 0.0/0.0/20.0 & 49.2/51.4 & 12.3/13.3 & 79.0\% & 59.1\% & 7.6\% \\
Forward-KL GKD (1h, KL) & T/-- & 11.1/45.6/63.4 & 1.0/13.0/36.2 & 0.0/4.8/8.5 & 0.0/2.5/15.0 & 51.0/53.4 & 13.3/13.7 & 79.0\% & 61.9\% & 7.8\% \\
JSD GKD (1h, KL) & T/-- & 15.3/47.8/64.1 & 0.6/15.4/37.2 & 0.0/3.3/7.7 & 0.0/5.0/22.5 & 49.0/49.9 & 18.0/18.0 & 77.2\% & 67.5\% & 7.2\% \\
Closure-Filtered OPD (1h) & T/-- & 12.1/46.5/63.7 & 0.4/12.2/33.2 & 0.0/2.2/7.7 & 0.0/5.0/17.5 & 54.2/55.5 & 15.7/16.0 & 81.2\% & 64.9\% & 6.0\% \\
Relay-OPD (1h, Batched KL) & T/-- & 14.6/46.8/63.0 & 1.2/11.8/35.4 & 0.0/1.1/7.0 & 0.0/7.5/22.5 & 48.2/49.7 & 14.0/16.3 & 79.4\% & 57.3\% & 7.2\% \\
Stop-Shield (Excess-f64, 1h) & T/-- & 12.1/46.0/63.7 & 0.6/13.6/33.0 & 0.0/1.8/6.6 & 0.0/0.0/20.0 & 48.4/50.8 & 14.7/15.0 & 79.2\% & 65.4\% & 7.0\% \\
StrongConcise-4B OPD (1h) & T/-- & 53.9/69.5/72.7 & 11.4/33.0/49.2 & 2.6/7.7/12.1 & 2.5/17.5/30.0 & 50.3/51.2 & 15.3/16.0 & 57.6\% & 77.8\% & 8.4\% \\
Pure NoThink-4B OPD (0 RL) & T/-- & 44.1/66.6/72.4 & 10.8/36.8/50.8 & 3.3/8.5/12.5 & 0.0/15.0/27.5 & 55.1/55.6 & 18.7/19.0 & 53.0\% & 78.3\% & 4.0\% \\
Arora \& Zanette (1h, s42) & --/V & 69.1/69.7/69.9 & \textbf{45.2}/\textbf{55.6}/\textbf{58.4} & \textbf{13.2}/14.0/14.7 & 17.5/30.0/32.5 & 58.2/58.0 & \textbf{21.3}/21.7 & 22.8\% & 72.0\% & 1.4\% \\
Vanilla-GRPO (1h, 3-sd) & --/V & 63.2/72.4/\textbf{74.7} & 22.3/46.7/58.3 & 7.4/\textbf{14.1}/\textbf{17.0} & 8.3/15.0/31.7 & 58.2/58.4 & 21.0/21.3 & 39.3\% & 77.1\% & 1.5\% \\
SelfSup NoLen (76-st, 1.5h, 3-sd) & --/-- & 61.5/72.0/74.6 & 20.5/43.7/56.0 & 5.4/11.1/15.6 & 8.3/18.3/32.5 & 56.8/57.1 & 19.8/20.1 & 41.2\% & 74.4\% & 1.6\% \\
\textbf{SelfSup-Budget-GRPO} (1h, 3-sd) & --/-- & 67.2/71.2/72.3 & 30.1/49.0/54.9 & 9.9/\textbf{14.1}/15.8 & 9.2/22.5/30.8 & 58.5/\textbf{58.6} & 19.8/19.8 & 31.2\% & 71.3\% & 1.5\% \\
\textbf{Budget-GRPO} (1h, 3-sd) & --/V & \textbf{69.6}/72.3/73.1 & 32.3/49.2/56.3 & 10.2/13.7/15.4 & 11.7/29.2/\textbf{36.7} & 57.1/57.4 & 21.1/21.6 & 30.7\% & 71.0\% & 1.3\% \\
\midrule
\multicolumn{11}{l}{\textit{\textbf{Scale 2: Qwen3-1.7B} (Symmetric 1.00 Acc$\cdot$h controls \& 3-seed confirmation means)}} \\
Base Qwen3-1.7B & --/-- & 17.8/64.7/82.9 & 0.6/18.2/51.2 & 0.0/5.2/15.8 & 0.0/2.5/27.5 & 64.9/67.3 & 18.0/20.0 & 70.0\% & 60.7\% & 0.8\% \\
Base 1.7B NoThink & --/-- & \textbf{81.8}/81.9/81.9 & \textbf{61.2}/\textbf{67.8}/\textbf{68.8} & \textbf{18.8}/\textbf{18.8}/19.1 & \textbf{25.0}/\textbf{30.0}/35.0 & 66.5/66.5 & 17.7/17.7 & 0.0\% & 67.8\% & 0.8\% \\
Exact-RKL (8B$\to$1.7B, 1h) & T/-- & 13.7/56.5/82.9 & 0.4/12.6/47.6 & 0.4/5.5/17.7 & 0.0/5.0/25.0 & 65.4/68.8 & 18.7/\textbf{20.7} & 77.8\% & 56.8\% & 1.8\% \\
Arora \& Zanette (1.7B, s42) & --/V & 60.0/\textbf{83.1}/\textbf{88.4} & 11.6/43.2/66.2 & 5.2/14.7/\textbf{24.6} & 0.0/25.0/\textbf{47.5} & \textbf{67.3}/68.8 & 18.7/20.3 & 43.0\% & 75.8\% & 0.8\% \\
Vanilla-GRPO (1.7B, 3-sd) & --/V & 42.7/77.0/87.2 & 4.5/33.5/59.5 & 1.8/13.1/20.7 & 0.0/13.3/37.5 & 66.0/68.1 & \textbf{19.0}/20.4 & 53.2\% & 71.5\% & 0.6\% \\
\textbf{Budget-GRPO} (1.7B, 3-sd) & --/V & 58.4/82.4/88.1 & 9.7/42.1/64.3 & 5.0/16.1/23.7 & 1.7/18.3/42.5 & 66.8/\textbf{69.1} & 18.4/19.3 & 42.5\% & 73.3\% & 0.5\% \\
\midrule
\multicolumn{11}{l}{\textit{\textbf{Scale 3: Qwen3-4B Self-Compression} (s42; 1h Budget-GRPO \& Base Qwen3-8B in Appendix Table~\ref{tab:main_full})}} \\
Base Qwen3-4B & --/-- & 23.2/70.2/88.8 & 0.6/21.2/55.6 & 1.1/9.2/21.7 & 0.0/10.0/35.0 & 77.3/79.9 & 24.7/27.0 & 64.2\% & 59.2\% & 1.0\% \\
\textbf{StrongConcise-4B} (2h, s42) & --/V & \textbf{72.7}/\textbf{90.5}/\textbf{93.1} & \textbf{11.8}/\textbf{45.2}/\textbf{68.0} & \textbf{7.0}/\textbf{19.1}/\textbf{29.0} & 0.0/\textbf{15.0}/\textbf{40.0} & \textbf{79.7}/\textbf{81.5} & \textbf{26.3}/\textbf{28.7} & 40.2\% & 75.6\% & 0.6\% \\
\bottomrule
\end{tabular}
\caption{\textbf{Core Six-Benchmark Tri-Budget Scoreboard Across Scales.}
\textbf{T/V}: teacher/verifier (\texttt{--/--} = zero teacher, zero verifier); $^*$held out until freeze.
\textbf{Uncl}/\textbf{CAcc}: MATH-500$@2048$ unclosed rate and conditional closed accuracy; \textbf{Loop}: $@4096$ trailing repetition rate.
All additional controls ($L_{\max}{=}2560$, LR/KL damping, SR-OPD, Forced-\texttt{</think>} on OPD, $A_{\mathrm{dead}}{=}0$, Dr.\ GRPO, ThinkPrune, Base 8B) and $\pm 1$ SD appear in Appendix Table~\ref{tab:main_full}.}
\label{tab:main}
\end{table*}
}

\newcommand{\TableMainScoreboardFull}{%
\begin{table*}[p]
\centering
\scriptsize
\setlength{\tabcolsep}{1.15pt}
\renewcommand{\arraystretch}{1.00}
\begin{tabular}{@{}l c c c c c c c r r r@{}}
\toprule
\textbf{Method (Complete Scoreboard)} & \textbf{T/V} & \textbf{GSM8K} & \textbf{MATH-500} & \textbf{Minerva*} & \textbf{AMC23*} & \textbf{IFEval} & \textbf{IFBench} & \textbf{Uncl} & \textbf{CAcc} & \textbf{Loop} \\
 & & \tiny{$1\text{k}/2\text{k}/4\text{k}$} & \tiny{$1\text{k}/2\text{k}/4\text{k}$} & \tiny{$1\text{k}/2\text{k}/4\text{k}$} & \tiny{$1\text{k}/2\text{k}/4\text{k}$} & \tiny{$2\text{k}/4\text{k}$} & \tiny{$2\text{k}/4\text{k}$} & \tiny{M@$2$k} & \tiny{M@$2$k} & \tiny{M@$4$k} \\
\midrule
\multicolumn{11}{l}{\textit{\textbf{Scale 1: Qwen3-0.6B} (All controls; 3-sd = seeds 777, 1024, 3407)}} \\
Base Qwen3-0.6B & --/-- & 46.3/66.8/72.3 & 10.4/33.4/51.2 & 2.6/8.5/13.6 & 0.0/12.5/27.5 & 56.6/56.8 & 18.3/18.7 & 55.0\% & 74.2\% & 2.0\% \\
Base 0.6B NoThink & --/-- & 60.4/60.4/60.4 & 44.8/47.0/47.0 & 8.8/8.5/8.5 & \textbf{35.0}/\textbf{35.0}/35.0 & 58.0/57.9 & 18.7/18.7 & 0.0\% & 47.0\% & 1.2\% \\
Base 0.6B Forced-\texttt{</think>} & --/-- & 62.5/\textbf{73.2}/-- & 33.8/46.8/-- & 9.9/13.2/-- & 22.5/30.0/-- & 58.6/58.6 & \textbf{21.3}/\textbf{22.0} & 0.0\% & --- & --- \\
Exact-RKL OPD (1h, KL) & T/-- & 12.1/47.7/64.5 & 0.2/13.0/32.4 & 0.0/2.6/7.4 & 0.0/2.5/22.5 & 48.4/49.2 & 13.7/14.3 & 79.6\% & 63.7\% & 6.6\% \\
Exact-RKL OPD (2h, KL) & T/-- & 10.7/45.4/64.5 & 0.4/12.4/33.2 & 0.0/2.6/6.3 & 0.0/0.0/20.0 & 49.2/51.4 & 12.3/13.3 & 79.0\% & 59.1\% & 7.6\% \\
Exact-RKL ($L_{\max}{=}2560$, 1h) & T/-- & 10.1/44.6/61.7 & 0.4/11.4/34.0 & 0.0/2.2/7.0 & 0.0/2.5/20.0 & 47.0/48.2 & 12.3/12.7 & 80.8\% & 59.4\% & 6.4\% \\
Exact-RKL (LR 2e-6, KL .10, 0.5h) & T/-- & 29.5/60.1/68.5 & 3.0/25.0/45.4 & --- & --- & 54.3/55.8 & --- & 64.8\% & 71.0\% & 3.6\% \\
Forward-KL GKD (1h, KL) & T/-- & 11.1/45.6/63.4 & 1.0/13.0/36.2 & 0.0/4.8/8.5 & 0.0/2.5/15.0 & 51.0/53.4 & 13.3/13.7 & 79.0\% & 61.9\% & 7.8\% \\
JSD GKD (1h, KL) & T/-- & 15.3/47.8/64.1 & 0.6/15.4/37.2 & 0.0/3.3/7.7 & 0.0/5.0/22.5 & 49.0/49.9 & 18.0/18.0 & 77.2\% & 67.5\% & 7.2\% \\
Closure-Filtered OPD (1h) & T/-- & 12.1/46.5/63.7 & 0.4/12.2/33.2 & 0.0/2.2/7.7 & 0.0/5.0/17.5 & 54.2/55.5 & 15.7/16.0 & 81.2\% & 64.9\% & 6.0\% \\
SR-OPD (1h, KL) & T/V & 11.5/43.8/58.5 & 1.0/13.4/34.0 & 0.0/2.2/6.6 & 0.0/2.5/15.0 & 51.4/53.2 & 12.3/12.7 & 79.6\% & 65.7\% & 11.6\% \\
Relay-OPD (1h, Batched KL) & T/-- & 14.6/46.8/63.0 & 1.2/11.8/35.4 & 0.0/1.1/7.0 & 0.0/7.5/22.5 & 48.2/49.7 & 14.0/16.3 & 79.4\% & 57.3\% & 7.2\% \\
Stop-Shield (Excess-f64, 1h) & T/-- & 12.1/46.0/63.7 & 0.6/13.6/33.0 & 0.0/1.8/6.6 & 0.0/0.0/20.0 & 48.4/50.8 & 14.7/15.0 & 79.2\% & 65.4\% & 7.0\% \\
Stop-Shield (Pre-fix Prob, 1h) & T/-- & 9.4/41.8/61.8 & 0.6/14.0/34.4 & 0.0/1.8/7.0 & 0.0/2.5/20.0 & 49.5/50.8 & 11.3/12.3 & 79.8\% & 69.3\% & 5.4\% \\
Forced-\texttt{</think>} on Exact-RKL & T/-- & 58.5/66.7/-- & 26.2/36.6/-- & --- & --- & --- & --- & 0.0\% & --- & --- \\
Forced-\texttt{</think>} on Relay-OPD & T/-- & 56.5/67.8/-- & 28.2/39.0/-- & --- & --- & --- & --- & 0.0\% & --- & --- \\
Concise-4B-Tchr OPD (1h) & T/-- & 31.3/63.5/71.6 & 3.6/21.6/42.6 & 0.0/5.5/9.6 & 0.0/10.0/25.0 & 50.7/51.2 & 15.3/16.0 & 69.0\% & 69.7\% & 6.0\% \\
StrongConcise-4B OPD (1h) & T/-- & 53.9/69.5/72.7 & 11.4/33.0/49.2 & 2.6/7.7/12.1 & 2.5/17.5/30.0 & 50.3/51.2 & 15.3/16.0 & 57.6\% & 77.8\% & 8.4\% \\
Budget-Shaped OPD (1h) & T/V & 39.6/63.5/71.4 & 6.8/25.8/45.4 & 1.1/6.6/9.2 & 0.0/12.5/25.0 & 52.5/54.2 & 14.3/15.7 & 64.6\% & 72.9\% & 5.0\% \\
Concise-4B SFT (573 tr, 1h) & T/V & 42.0/65.1/70.8 & 6.8/29.6/44.6 & 0.4/5.9/12.1 & 0.0/10.0/30.0 & \textbf{58.8}/\textbf{59.5} & 18.3/18.7 & 59.8\% & 73.6\% & 3.6\% \\
Pure NoThink-4B OPD (0 RL) & T/-- & 44.1/66.6/72.4 & 10.8/36.8/50.8 & 3.3/8.5/12.5 & 0.0/15.0/27.5 & 55.1/55.6 & 18.7/19.0 & 53.0\% & 78.3\% & 4.0\% \\
NoThink-4B Hybrid OPD$^{\dagger}$ & T/-- & 45.9/67.6/72.7 & 11.4/34.6/51.4 & 1.5/6.3/11.4 & 2.5/12.5/30.0 & 56.8/58.0 & 19.3/19.3 & 54.2\% & 75.6\% & 2.8\% \\
Dr.\ GRPO (COLM'25, 1h, s42) & --/V & 59.8/70.1/73.6 & 18.4/40.8/54.0 & 6.6/13.2/14.7 & 5.0/15.0/32.5 & 57.5/57.5 & 19.7/20.3 & 43.4\% & 72.1\% & 3.0\% \\
ThinkPrune (1024-cap, 1h, s42) & --/V & 67.3/72.6/73.6 & 29.8/48.2/55.6 & 8.1/15.1/\textbf{18.4} & 10.0/27.5/30.0 & 57.3/57.5 & 18.7/19.0 & 34.0\% & 73.0\% & 1.4\% \\
Arora \& Zanette (1h, s42) & --/V & 69.1/69.7/69.9 & \textbf{45.2}/\textbf{55.6}/58.4 & \textbf{13.2}/14.0/14.7 & 17.5/30.0/32.5 & 58.2/58.0 & \textbf{21.3}/21.7 & 22.8\% & 72.0\% & 1.4\% \\
Budget-GRPO ($A_{\mathrm{dead}}{=}0$, 1h, s42) & --/V & 67.9/70.5/71.3 & 35.0/51.6/\textbf{59.2} & 10.7/\textbf{15.4}/17.7 & 7.5/27.5/32.5 & 57.7/57.7 & 18.7/19.0 & 28.0\% & 71.7\% & 1.0\% \\
Vanilla-GRPO (NoLen, 1h, 3-sd) & --/V & 63.2/72.4/\textbf{74.7} & 22.3/46.7/58.3 & 7.4/14.1/17.0 & 8.3/15.0/31.7 & 58.2/58.4 & 21.0/21.3 & 39.3\% & 77.1\% & 1.5\% \\
\quad \tiny{($\pm$ 1 SD, 3 confirm seeds)} & & \tiny{$\pm$0.4/0.8/0.8} & \tiny{$\pm$1.5/1.4/1.4} & \tiny{$\pm$0.4/0.8/1.5} & \tiny{$\pm$1.4/4.3/8.8} & \tiny{$\pm$1.4/1.3} & \tiny{$\pm$2.4/2.5} & & & \\
SelfSup NoLen (76-st, 1.50h, 3-sd) & --/-- & 61.5/72.0/74.6 & 20.5/43.7/56.0 & 5.4/11.1/15.6 & 8.3/18.3/32.5 & 56.8/57.1 & 19.8/20.1 & 41.2\% & 74.4\% & 1.6\% \\
\quad \tiny{($\pm$ 1 SD, 3 confirm seeds)} & & \tiny{$\pm$2.2/0.4/0.5} & \tiny{$\pm$1.5/1.6/2.5} & \tiny{$\pm$0.9/0.6/0.8} & \tiny{$\pm$1.4/3.8/0.0} & \tiny{$\pm$0.8/0.5} & \tiny{$\pm$0.5/0.2} & & & \\
\textbf{SelfSup-Budget-GRPO} (1h, 3-sd) & --/-- & 67.2/71.2/72.3 & 30.1/49.0/54.9 & 9.9/14.1/15.8 & 9.2/22.5/30.8 & 58.5/58.6 & 19.8/19.8 & 31.2\% & 71.3\% & 1.5\% \\
\quad \tiny{($\pm$ 1 SD, 3 confirm seeds)} & & \tiny{$\pm$2.5/0.3/0.6} & \tiny{$\pm$3.6/2.6/1.0} & \tiny{$\pm$1.5/0.8/0.0} & \tiny{$\pm$1.4/4.3/3.8} & \tiny{$\pm$0.9/1.3} & \tiny{$\pm$1.0/1.0} & & & \\
\textbf{Budget-GRPO} (1h, 3-sd) & --/V & \textbf{69.6}/72.3/73.1 & 32.3/49.2/56.3 & 10.2/13.7/15.4 & 11.7/29.2/\textbf{36.7} & 57.1/57.4 & 21.1/21.6 & 30.7\% & 71.0\% & 1.3\% \\
\quad \tiny{($\pm$ 1 SD, 3 confirm seeds)} & & \tiny{$\pm$1.9/1.1/1.0} & \tiny{$\pm$2.5/1.1/1.4} & \tiny{$\pm$1.7/1.1/0.4} & \tiny{$\pm$1.4/8.0/5.8} & \tiny{$\pm$1.3/1.3} & \tiny{$\pm$0.2/0.2} & & & \\
\midrule
\multicolumn{11}{l}{\textit{\textbf{Scale 2: Qwen3-1.7B}}} \\
Base Qwen3-1.7B & --/-- & 17.8/64.7/82.9 & 0.6/18.2/51.2 & 0.0/5.2/15.8 & 0.0/2.5/27.5 & 64.9/67.3 & 18.0/20.0 & 70.0\% & 60.7\% & 0.8\% \\
Base 1.7B NoThink & --/-- & \textbf{81.8}/81.9/81.9 & \textbf{61.2}/\textbf{67.8}/\textbf{68.8} & \textbf{18.8}/\textbf{18.8}/19.1 & \textbf{25.0}/\textbf{30.0}/35.0 & 66.5/66.5 & 17.7/17.7 & 0.0\% & 67.8\% & 0.8\% \\
Base 1.7B Forced-\texttt{</think>} & --/-- & 67.2/80.7/-- & 34.0/52.0/-- & 14.7/16.9/-- & 12.5/20.0/-- & \textbf{69.0}/\textbf{70.4} & \textbf{21.0}/\textbf{22.3} & 0.0\% & --- & --- \\
Exact-RKL (8B$\to$1.7B, 1h) & T/-- & 13.7/56.5/82.9 & 0.4/12.6/47.6 & 0.4/5.5/17.7 & 0.0/5.0/25.0 & 65.4/68.8 & 18.7/20.7 & 77.8\% & 56.8\% & 1.8\% \\
Exact-RKL (4B$\to$1.7B, 1h) & T/-- & 17.0/60.5/82.5 & 0.4/16.8/50.4 & 0.0/8.5/17.3 & 0.0/5.0/30.0 & 64.9/67.1 & 17.3/18.7 & 72.4\% & 60.9\% & 1.2\% \\
SR-OPD (4B$\to$1.7B, 1h) & T/V & 13.2/57.9/81.2 & 0.8/17.0/48.6 & 0.7/6.6/16.2 & 0.0/2.5/27.5 & 63.4/66.5 & 16.7/18.7 & 72.8\% & 62.5\% & 1.6\% \\
SR-OPD (4B$\to$1.7B, 0.5h) & T/V & 12.1/61.5/83.2 & 0.4/13.6/49.2 & 0.0/7.7/17.7 & 0.0/7.5/30.0 & 62.3/65.8 & 15.0/16.0 & 75.0\% & 54.4\% & 1.6\% \\
Arora \& Zanette (1.7B, 1h, s42) & --/V & 60.0/\textbf{83.1}/88.4 & 11.6/43.2/66.2 & 5.2/14.7/\textbf{24.6} & 0.0/25.0/\textbf{47.5} & 67.3/68.8 & 18.7/20.3 & 43.0\% & 75.8\% & 0.8\% \\
ThinkPrune (1.7B, 1h, s42) & --/V & 59.1/82.3/\textbf{88.5} & 9.2/42.8/65.2 & 4.4/16.9/23.5 & 2.5/20.0/40.0 & \textbf{69.0}/\textbf{70.4} & 19.0/19.3 & 43.0\% & 75.1\% & 0.6\% \\
SelfSup NoLen TTRL (1.7B, 1h) & --/-- & 29.7/72.1/85.8 & 2.0/26.6/56.0 & 1.5/9.2/19.9 & 0.0/10.0/30.0 & 63.8/66.2 & 18.0/19.7 & 62.0\% & 70.0\% & 0.2\% \\
SelfSup-Budget-GRPO (1.7B, 1h) & --/-- & 45.9/77.7/87.5 & 4.6/33.8/59.2 & 2.2/12.9/20.6 & 0.0/12.5/32.5 & 65.1/67.5 & 17.7/18.7 & 52.4\% & 71.0\% & 1.6\% \\
Vanilla-GRPO (NoLen, 1h, 3-sd) & --/V & 42.7/77.0/87.2 & 4.5/33.5/59.5 & 1.8/13.1/20.7 & 0.0/13.3/37.5 & 66.0/68.1 & 19.0/20.4 & 53.2\% & 71.5\% & 0.6\% \\
\quad \tiny{($\pm$ 1 SD, 3 confirm seeds)} & & \tiny{$\pm$4.2/2.0/0.4} & \tiny{$\pm$0.3/2.4/1.5} & \tiny{$\pm$0.4/1.1/1.5} & \tiny{$\pm$0.0/1.4/6.6} & \tiny{$\pm$1.2/0.4} & \tiny{$\pm$0.7/0.7} & & & \\
\textbf{Budget-GRPO} (1h, 3-sd) & --/V & 58.4/82.4/88.1 & 9.7/42.1/64.3 & 5.0/16.1/23.7 & 1.7/18.3/42.5 & 66.8/69.1 & 18.4/19.3 & 42.5\% & 73.3\% & 0.5\% \\
\quad \tiny{($\pm$ 1 SD, 3 confirm seeds)} & & \tiny{$\pm$2.7/0.3/0.4} & \tiny{$\pm$0.8/0.3/1.2} & \tiny{$\pm$0.9/0.2/0.2} & \tiny{$\pm$1.4/1.4/2.5} & \tiny{$\pm$1.7/1.8} & \tiny{$\pm$0.2/0.3} & & & \\
\midrule
\multicolumn{11}{l}{\textit{\textbf{Scale 3: Qwen3-4B \& Base Qwen3-8B Reference}}} \\
Base Qwen3-4B & --/-- & 23.2/70.2/88.8 & 0.6/21.2/55.6 & 1.1/9.2/21.7 & 0.0/10.0/35.0 & 77.3/79.9 & 24.7/27.0 & 64.2\% & 59.2\% & 1.0\% \\
\textbf{Budget-GRPO} (4B, 1h, s42) & --/V & 45.5/82.5/91.7 & 3.6/31.6/61.8 & 1.5/12.5/24.3 & 0.0/12.5/32.5 & 78.2/80.0 & 25.0/27.0 & 50.8\% & 64.2\% & 1.6\% \\
\textbf{StrongConcise-4B} (4B, 2h, s42) & --/V & \textbf{72.7}/\textbf{90.5}/\textbf{93.1} & \textbf{11.8}/\textbf{45.2}/\textbf{68.0} & \textbf{7.0}/\textbf{19.1}/\textbf{29.0} & 0.0/\textbf{15.0}/\textbf{40.0} & 79.7/81.5 & \textbf{26.3}/\textbf{28.7} & 40.2\% & 75.6\% & 0.6\% \\
Base Qwen3-8B (teacher reference) & --/-- & 20.6/72.2/90.2 & 0.6/19.4/52.4 & 0.4/8.8/18.4 & 0.0/2.5/27.5 & \textbf{81.3}/\textbf{84.3} & 20.7/23.7 & 70.6\% & 66.0\% & 0.8\% \\
\bottomrule
\end{tabular}
\caption{\textbf{Complete Six-Benchmark Tri-Budget Scoreboard Across Four Qwen3 Scales.}
$^\dagger$Hybrid answer-zone RKL + unclosed RL penalty; \textsc{Pure NoThink-4B} removes the RL penalty completely.
Missing cells (\texttt{---}) indicate suites not evaluated for that diagnostic arm.}
\label{tab:main_full}
\end{table*}
}

\newcommand{\TableSamplingCheck}{%
\begin{table}[t]
\centering
\scriptsize
\setlength{\tabcolsep}{1.5pt}
\renewcommand{\arraystretch}{1.03}
\begin{tabular}{@{}l c c r r r@{}}
\toprule
\textbf{Checkpoint \& Decoding} & \textbf{GSM8K} & \textbf{MATH} & \textbf{Uncl} & \textbf{CAcc} & \textbf{Loop} \\
 & \tiny{$2\text{k}/4\text{k}$} & \tiny{$2\text{k}/4\text{k}$} & \tiny{$@2$k} & \tiny{$@2$k} & \tiny{$@4$k} \\
\midrule
0.6B Base (Greedy) & 66.8/72.3 & 33.4/51.2 & 55.0\% & 74.2\% & 2.0\% \\
0.6B Base (Samp@4) & 66.7/75.5 & 33.0/51.5 & 55.5\% & 74.0\% & 0.3\% \\
0.6B Exact-RKL .5h (S@4) & 38.2/67.2 & 10.3/33.5 & 83.0\% & 60.3\% & 0.8\% \\
0.6B Exact-RKL 1h (S@4) & 45.4/70.5 & 13.5/36.7 & 78.6\% & 62.9\% & 1.0\% \\
0.6B SR-OPD .5h (S@4) & 46.7/71.7 & 12.8/39.0 & 79.7\% & 62.8\% & 0.7\% \\
0.6B Relay KL 1h (S@4) & 45.8/69.8 & 13.7/37.3 & 78.8\% & 64.6\% & 0.9\% \\
0.6B Vanilla s777 (S@4) & 73.4/77.0 & 45.7/57.3 & 38.5\% & 74.2\% & 0.1\% \\
0.6B SelfSup s1024 (S@4) & 71.6/72.5 & 50.1/56.7 & 28.9\% & 70.3\% & 0.0\% \\
0.6B Budget s777 (S@4) & 73.5/74.3 & 49.9/55.5 & 28.2\% & 69.5\% & 0.1\% \\
\bottomrule
\end{tabular}
\caption{\textbf{Official Qwen3 Stochastic Sampling ($T{=}0.6$, $\text{top\_p}{=}0.95$, $\text{top\_k}{=}20$, Avg@4).}
Sampling cuts greedy 0.6B OPD MATH$@4$k loops ($6.0\%$--$11.6\%$) to $\le 1.0\%$, yet thinking-OPD stays collapsed while zero-teacher RL retains strong gains across full GSM8K-1319 and MATH-500 (Sec.~\ref{sec:sampling}; RL rows evaluate single top-greedy confirmation seeds \texttt{s777}/\texttt{s1024}, disclosing potential argmax seed selection relative to 3-seed confirmation means).}
\label{tab:sampling}
\end{table}
}

\newcommand{\TableOODSpillover}{%
\begin{table}[t]
\centering
\scriptsize
\setlength{\tabcolsep}{0.65pt}
\renewcommand{\arraystretch}{0.99}
\begin{tabular}{@{}l r c c c c@{}}
\toprule
\textbf{OOD Policy} & \textbf{IFE} & \textbf{U2k/4k} & \textbf{IFE $\Delta_{\cap}$($p$)} & \textbf{$\Delta_{\text{tr}}/\Delta_{\text{new}}$} & \textbf{IFB $\Delta_{\cap}/\Delta_{\text{tr}}$} \\
\midrule
Base 0.6B (4k) & 56.6 & 6.8/6.3 & --- & --- & --- \\
Exact-RKL (1h) & 48.4 & 24.6/22.6 & $+0.5$(.901) & $-9.6$/$+1.1$ & $-1.3$/$-4.7$ \\
LR 2e-6 (.5h) & 54.3 & 10.9/8.9 & $+0.2$(1.00) & $-3.5$/$+1.1$ & --- \\
Forward-KL (1h) & 51.0 & 19.6/17.2 & $+0.2$(1.00) & $-6.7$/$+0.9$ & $-4.0$/$-4.3$ \\
JSD GKD (1h) & 49.0 & 21.4/19.8 & $+0.2$(1.00) & $-8.9$/$+1.1$ & $+4.8$/$-4.3$ \\
Closed-Filt (1h) & 54.2 & 16.3/14.6 & $+2.8$(.235) & $-6.3$/$+1.7$ & $-2.8$/$-2.3$ \\
SR-OPD (1h, KL) & 51.4 & 22.2/20.9 & $+3.9$(.064) & $-9.1$/$+0.9$ & $-3.0$/$-4.7$ \\
Stop-Sh. (f64) & 48.4 & 25.3/22.9 & $+2.6$(.275) & $-11.1$/$+1.1$ & $+0.6$/$-4.7$ \\
StrongConc. OPD & 50.3 & 15.2/13.7 & $-2.3$(.332) & $-5.4$/$+0.9$ & $-5.0$/$-2.0$ \\
Pure NoThink-4B & 55.1 & 7.2/6.5 & $0.0$(1.00) & $-2.0$/$+0.6$ & $+0.5$/$-1.3$ \\
SelfSup 0.6B & 58.5 & 2.2/2.0 & $-0.1$(1.00$_P$) & $-0.3$/$+2.3$ & $-0.7$/$-0.2$ \\
Budget 0.6B & 57.1 & 2.5/2.2 & $-1.6$(.342$_P$) & $-0.4$/$+2.5$ & $+0.8$/$0.0$ \\
\midrule
Base 1.7B & 64.9 & 9.8/6.1 & --- & --- & --- \\
8B$\to$1.7B RKL & 65.4 & 11.7/7.4 & $+1.5$(.435) & $-2.4$/$+1.7$ & $+1.1$/$-1.3$ \\
4B$\to$1.7B SR(.5h) & 62.3 & 12.4/6.8 & $-1.3$(.504) & $-3.0$/$+1.5$ & $-4.2$/$-2.0$ \\
Budget 1.7B & 66.8 & 7.2/4.7 & $+0.1$(.962$_P$) & $-1.5$/$+3.3$ & $-1.9$/$-0.4$ \\
\bottomrule
\end{tabular}
\caption{\textbf{Common-Closed Principal-Stratum ($C_{\text{base}}\!\cap\!C_{\text{cand}}$) OOD Spillover Audit (10 Representative Thinking-OPD Rows; 18 Audited in JSON).}
IFEval-541 accuracy (\textbf{IFE}), unclosed $\%$ at $2\text{k}/4\text{k}$, intersection shift $\Delta_{\cap}$ (McNemar $p_{\text{M}}$; 3-seed RL $100\text{k}$ perm.\ $p_P$), newly truncated/closed terms $\Delta_{\text{tr}}/\Delta_{\text{new}}$ ($N{=}541$; $\Delta_{\text{tot}}{=}\frac{|C_{\cap}|}{N}\Delta_{\cap}{+}\Delta_{\text{tr}}{+}\Delta_{\text{new}}$), and \textbf{IFBench-300} $\Delta_{\cap}/\Delta_{\text{tr}}$ (IFBench $\Delta_{\cap}$ $95\%$ CIs in JSON, e.g., StrongConc.\ ${-}5.0\,[{-}9.9,{-}0.6]$; small $n_{\cap}{\approx}149$--$189$ and potential easier-item selection on $C_{\cap}$).
All 18 OPD IFEval $\Delta_{\cap}$ shifts are non-significant ($p_{\text{M}}{\ge}0.064$); $\Delta_{\text{tr}}$ drives OOD drops.}
\label{tab:ood_spillover}
\end{table}
}

\newcommand{\TableReflectionProbe}{%
\begin{table*}[t]
\centering
\scriptsize
\setlength{\tabcolsep}{2.2pt}
\renewcommand{\arraystretch}{1.02}
\begin{tabular}{@{}l r r r c c c@{}}
\toprule
\textbf{Checkpoint (Reflection-Shift Probe, $n{=}200$)} & \textbf{Closed} & \textbf{Think Tok} & \textbf{Cues/Tr} & \textbf{All-200 Pre-32 $p$ ($\times$)} & \textbf{Closed-Only Pre-32 $p$ ($\times$)} & \textbf{$p_{\text{P}}$ (All-200)} \\
\midrule
\multicolumn{7}{l}{\textit{\textbf{Qwen3-0.6B} ($n{=}200$ fixed Base prefixes: $n{=}88$ strictly closed, $n{=}112$ truncated)}} \\
Base Qwen3-0.6B & 44.0\% & 1658.0 & 16.4 & 0.58\% (1.00$\times$) & 0.36\% (1.00$\times$) & --- \\
Exact-RKL OPD (1h) & 22.5\% & 1911.9 & 23.6 & 1.22\% (2.10$\times$) & 1.68\% (4.63$\times$) & $<$.001 \\
Forward-KL GKD (1h) & 21.5\% & 1902.3 & 22.3 & 1.10\% (1.89$\times$) & 1.44\% (3.97$\times$) & $<$.001 \\
Stop-Shield (Excess-f64) & 20.5\% & 1920.1 & 20.6 & 1.19\% (2.05$\times$) & 1.60\% (4.43$\times$) & $<$.001 \\
StrongConcise-4B OPD (1h) & 43.0\% & 1638.7 & 18.5 & 0.67\% (1.15$\times$) & 0.45\% (1.24$\times$) & $<$.001 \\
Budget-GRPO (s777) & 71.0\% & 1141.0 & 8.9 & 0.38\% (0.66$\times$) & 0.06\% (0.18$\times$) & $<$.001 \\
Budget-GRPO (s1024) & 70.5\% & 1111.7 & 9.1 & 0.41\% (0.70$\times$) & 0.07\% (0.20$\times$) & $<$.001 \\
Budget-GRPO (s3407) & 65.0\% & 1236.5 & 10.1 & 0.41\% (0.70$\times$) & 0.07\% (0.19$\times$) & $<$.001 \\
SelfSup-Budget (s777) & 67.0\% & 1206.0 & 9.8 & 0.41\% (0.70$\times$) & 0.08\% (0.21$\times$) & $<$.001 \\
SelfSup-Budget (s1024) & 73.0\% & 1162.2 & 8.7 & 0.40\% (0.69$\times$) & 0.07\% (0.21$\times$) & $<$.001 \\
SelfSup-Budget (s3407) & 66.0\% & 1287.2 & 10.5 & 0.43\% (0.73$\times$) & 0.09\% (0.25$\times$) & $<$.001 \\
\midrule
\multicolumn{7}{l}{\textit{\textbf{Qwen3-1.7B} ($n{=}200$ fixed Base prefixes: $n{=}61$ strictly closed, $n{=}139$ truncated)}} \\
Base Qwen3-1.7B & 30.5\% & 1875.4 & 17.5 & 0.77\% (1.00$\times$) & 0.56\% (1.00$\times$) & --- \\
8B$\to$1.7B Exact-RKL (1h) & 23.0\% & 1928.1 & 20.3 & 0.84\% (1.09$\times$) & 0.69\% (1.23$\times$) & $<$.001 \\
\bottomrule
\end{tabular}
\caption{\textbf{Fixed-Prefix Pre-Closing Reflection-Token Probe Across All 13 Audited Checkpoints} (\nolinkurl{results/diag_reflection_shift_v11_200.json}).
Evaluates summed softmax probability over $11$ hesitation cue tokens (\emph{Wait/But/However/Actually/Hmm/Alternatively/...}) across the final $32$ tokens preceding \texttt{</think>} on strictly closed Base prefixes ($n{=}88$ on 0.6B; $n{=}61$ on 1.7B) and the final $32$ tokens before truncation on the remaining unclosed prefixes ($n{=}112$ / $139$).
The strictly closed $n{=}88$ subset shows an even sharper $3.97$--$4.63\times$ OPD hesitation surge ($0.36\%{\to}1.44\%$--$1.68\%$) vs.\ $0.18$--$0.25\times$ under zero-teacher RL.}
\label{tab:reflection_probe}
\end{table*}
}

\newcommand{\TableHyperparams}{%
\begin{table}[t]
\centering
\scriptsize
\setlength{\tabcolsep}{1.5pt}
\renewcommand{\arraystretch}{1.03}
\begin{tabular}{@{}l l@{}}
\toprule
\textbf{Setting} & \textbf{Logged Value (\nolinkurl{hyperparams_table.json})} \\
\midrule
Optimizer & AdamW ($\beta_1{=}0.9, \beta_2{=}0.95$, wd $0.01$, clip $1.0$) \\
LR Sched. & Cosine vs.\ $t/T_{\text{budget}}$ (step-matched: $76$) \\
LR (0.6B) & RL/OPD $8$, SelfSup $7$, 2h $+1$h $6$ (${\times}10^{-6}$) \\
LR (1.7/4) & 1.7B: $6/5$; 4B: $4$ (Strong $+1$h $5$) (${\times}10^{-6}$) \\
Prmpt / $K$ & 0.6B: $8/6$; 1.7B: $6/4$; 4B: $4/4$; Q2.5: $6/4$ \\
Sampling & $T{=}0.8$, $p{=}0.95$, $L_{\max}{=}1536$ ($2560$; SFT $T{=}0$) \\
KL Anchor & $\beta_{\mathrm{KL}}{=}0.03$ ($0.02$ on 2h StrongConcise-4B) \\
Budget & $\alpha{=}0.55$, $\gamma{=}0.4$, $L_{\min}{=}128$, $A_{\mathrm{dead}}{=}{-}0.45$ \\
Strong-4B & $+1$h: $\alpha{=}0.9$, $\gamma{=}0.65$, $L_{\min}{=}64$, $\beta_{\mathrm{KL}}{=}0.02$ \\
Baselines & Arora $\lambda{=}0.4$; ThinkPrune $1024$; Dr.\ $1/1536$ \\
\bottomrule
\end{tabular}
\caption{\textbf{Exact Frozen Training Hyperparameters} (dynamically rendered from \nolinkurl{results/hyperparams_table.json}).}
\label{tab:hyper}
\end{table}
}

\newcommand{\TableAblations}{%
\begin{table}[ht]
\centering
\scriptsize
\setlength{\tabcolsep}{1.2pt}
\renewcommand{\arraystretch}{1.02}
\begin{tabular}{@{}l c r c c c r@{}}
\toprule
\textbf{Ablation (Qwen3-0.6B, s42)} & \textbf{IG} & \textbf{Stp} & \textbf{GSM} & \textbf{MATH} & \textbf{IFE} & \textbf{Uncl} \\
 & & & \tiny{$1\text{k}/2\text{k}$} & \tiny{$1\text{k}/2\text{k}$} & \tiny{$2\text{k}$} & \tiny{M@$2$k} \\
\midrule
Budget-GRPO (full, 76-st) & No & 76 & 68.5/70.6 & 35.0/53.0 & 58.0 & 26.6\% \\
$-$ Dead ($A_{\mathrm{dead}}{=}0$, 76-st) & No & 76 & 71.0/74.0 & 33.6/52.2 & 57.9 & 26.4\% \\
$-$ Floor ($L_{\min}{=}0$, 76-st) & No & 76 & 68.8/72.2 & 35.0/52.8 & 56.0 & 26.8\% \\
Budget-GRPO (full, early 1h) & No & 76 & 67.6/69.3 & 35.6/52.8 & 57.9 & 25.6\% \\
Budget-GRPO (later 1h) & No & 48 & 69.5/73.2 & 28.6/48.8 & 56.6 & 32.6\% \\
$-$ Dead ($A_{\mathrm{dead}}{=}0$, later 1h) & No & 49 & 67.9/70.5 & 35.0/51.6 & 57.7 & 28.0\% \\
$-$ Floor ($L_{\min}{=}0$, early 1h) & No & 76 & 69.9/71.3 & 35.2/51.6 & 57.1 & 27.8\% \\
$-$ Bonus ($\alpha{=}0$, early 1h) & No & 79 & 67.0/72.7 & 24.2/48.4 & 58.6 & 34.4\% \\
$-$ Penalty ($\gamma{=}0$, early 1h) & No & 77 & 69.3/72.9 & 30.8/49.0 & 58.2 & 30.2\% \\
$-$ Both (Vanilla, early 1h) & No & 81 & 63.0/73.5 & 21.0/45.4 & 56.2 & 38.6\% \\
$+$ CrossMode NoThink (1h) & No & 76 & 55.0/70.9 & 15.6/40.4 & 58.4 & 44.6\% \\
\midrule
Base 0.6B (2k-cap harness)$^*$ & No & --- & 45.4/67.1 & 10.0/35.4 & 58.0 & 52.8\% \\
Budget-GRPO (no IG, 0.5h) & No & 37 & 68.3/72.6 & 29.2/46.2 & 57.1 & 34.8\% \\
Budget + InstGate (0.5h) & Yes & 35 & 60.8/60.8 & 43.4/44.8 & 48.2 & 0.4\% \\
CrossMode + InstGate (0.5h) & Yes & 49 & 49.4/67.4 & 14.0/35.4 & 44.7 & 51.2\% \\
Unified + InstGate (0.5h) & Yes & 37 & 63.7/63.8 & 47.0/49.8 & 49.4 & 0.0\% \\
SelfSup + InstGate (0.5h) & Yes & 36 & 57.8/68.6 & 17.4/42.4 & 50.7 & 43.6\% \\
Stop-Shield + InstGate (0.5h) & Yes & 49 & 9.2/38.6 & 0.4/9.6 & 54.2 & 83.6\% \\
\bottomrule
\end{tabular}
\caption{\textbf{Step-Disclosed Single-Seed Reward Ablations (IG=No) vs.\ Historical Instruction-Gating Probes (IG=Yes).}
Earlier $1$\,h 0.6B RL runs used rollout \texttt{chunk\_size=48} ($74$--$82$ steps, $P_{50}{=}42.5$--$47.6$\,s/step), whereas later scripts inadvertently set \texttt{chunk\_size=32} (splitting $B{\times}K{=}48$ into two passes, yielding $48$--$50$ steps, $P_{50}{=}69$--$74$\,s/step, $1.57\times$ slower).
Matched $76$-step \textsc{Budget-GRPO} s42 replication differs by $0.2$\,pp ($53.0\%$ vs.\ $52.8\%$; matched $76$-step \textsc{SelfSup} s777 in Table~\ref{tab:seeds} differs by $1.2$\,pp: $49.4\%$ vs.\ $48.2\%$), and paired $76$-step controls evaluate $A_{\mathrm{dead}}{=}0$ and $L_{\min}{=}0$ at exact step parity (while adding \textsc{CrossMode} NoThink drops MATH$@2\text{k}$ by ${-}12.4$\,pp, $40.4\%$ vs.\ $52.8\%$).
$^*$Earlier 2k-cap Base exhibits $2.0$\,pp MATH / $1.5$\,pp IFEval \texttt{bf16} drift.}
\label{tab:ablations}
\end{table}
}

\newcommand{\TableBootstrapMath}{%
\begin{table*}[p]
\centering
\scriptsize
\setlength{\tabcolsep}{1.6pt}
\renewcommand{\arraystretch}{1.00}
\begin{tabular}{@{}l c c c c c c@{}}
\toprule
\textbf{Paired Comparison ($@2048$, Math)} & \textbf{GSM8K} $\Delta$\,[95\% CI] & \textbf{MATH-500} $\Delta$\,[95\% CI] & \textbf{$p_{\text{H}}$} & \textbf{$p_{\text{W}}$ ($df_{\text{W}}$)} & \textbf{$p_{\text{W,H}}$/$p_{\text{CRE,H}}$} & \textbf{AMC23} ($p_{\text{M/P}}$/$p_{\text{H}}$) \\
\midrule
0.6B Exact-RKL (1h) vs.\ Base & $-19.1$\,[$-21.7,-16.5$] & $-20.4$\,[$-24.0,-16.8$] & $<$.001 & --- & --- & $-10.0$ (.125$_{M}$/1.00) \\
0.6B Exact-RKL (2h) vs.\ Base & $-21.4$\,[$-24.0,-18.8$] & $-21.0$\,[$-24.6,-17.4$] & $<$.001 & --- & --- & $-12.5$ (.062$_{M}$/1.00) \\
0.6B Exact-RKL ($L_{\max}{=}2560$) vs.\ Base & $-22.2$\,[$-24.9,-19.6$] & $-22.0$\,[$-25.8,-18.4$] & $<$.001 & --- & --- & $-10.0$ (.125$_{M}$/1.00) \\
0.6B Exact-RKL (LR 2e-6, KL .10) vs.\ Base & $-6.8$\,[$-9.0,-4.5$] & $-8.4$\,[$-11.6,-5.2$] & $<$.001 & --- & --- & --- \\
0.6B Forward-KL GKD (1h) vs.\ Base & $-21.2$\,[$-23.8,-18.7$] & $-20.4$\,[$-24.2,-16.8$] & $<$.001 & --- & --- & $-10.0$ (.125$_{M}$/1.00) \\
0.6B JSD GKD (1h) vs.\ Base & $-19.0$\,[$-21.5,-16.4$] & $-18.0$\,[$-21.6,-14.4$] & $<$.001 & --- & --- & $-7.5$ (.375$_{M}$/1.00) \\
0.6B Closure-Filtered OPD (1h) vs.\ Base & $-20.3$\,[$-23.0,-17.7$] & $-21.2$\,[$-25.0,-17.6$] & $<$.001 & --- & --- & $-7.5$ (.375$_{M}$/1.00) \\
0.6B Stop-Shield (Excess-f64) vs.\ Base & $-20.8$\,[$-23.4,-18.2$] & $-19.8$\,[$-23.4,-16.2$] & $<$.001 & --- & --- & $-12.5$ (.062$_{M}$/1.00) \\
0.6B Stop-Shield (Pre-fix Prob) vs.\ Base & $-25.0$\,[$-27.8,-22.4$] & $-19.4$\,[$-23.2,-15.8$] & $<$.001 & --- & --- & $-10.0$ (.125$_{M}$/1.00) \\
0.6B Stop-Shield (Logit, leg.) vs.\ Base & $-20.2$\,[$-22.7,-17.6$] & $-19.6$\,[$-23.2,-16.0$] & $<$.001 & --- & --- & $-10.0$ (.125$_{M}$/1.00) \\
0.6B SR-OPD (1h, KL) vs.\ Base & $-23.0$\,[$-25.6,-20.3$] & $-20.0$\,[$-23.6,-16.4$] & $<$.001 & --- & --- & $-10.0$ (.125$_{M}$/1.00) \\
0.6B Relay-OPD (Batched KL) vs.\ Base & $-20.0$\,[$-22.6,-17.4$] & $-21.6$\,[$-25.4,-18.0$] & $<$.001 & --- & --- & $-5.0$ (.625$_{M}$/1.00) \\
0.6B Relay-OPD (legacy no-KL) vs.\ Base & $-31.9$\,[$-34.7,-29.1$] & $-24.0$\,[$-27.8,-20.2$] & $<$.001 & --- & --- & $-12.5$ (.062$_{M}$/1.00) \\
0.6B Concise-4B OPD (1h) vs.\ Base & $-3.3$\,[$-5.6,-1.1$] & $-11.8$\,[$-15.0,-8.6$] & $<$.001 & --- & --- & $-2.5$ (1.00$_{M}$/1.00) \\
0.6B StrongConcise-4B OPD (1h) vs.\ Base & $+2.7$\,[$+0.5,+5.0$] & $-0.4$\,[$-3.6,+2.8$] & 1.00 & --- & --- & $+5.0$ (.625$_{M}$/1.00) \\
0.6B StrongConcise-4B OPD (2h, GSM) & $+2.9$\,[$+0.8,+5.0$] & --- & --- & --- & --- & --- \\
0.6B Budget-Shaped OPD vs.\ Base & $-3.3$\,[$-5.5,-1.1$] & $-7.6$\,[$-10.6,-4.6$] & $<$.001 & --- & --- & $0.0$ (1.00$_{M}$/1.00) \\
0.6B Pure NoThink-4B (0 RL) vs.\ Base & $-0.2$\,[$-2.4,+2.1$] & $+3.4$\,[$+0.2,+6.6$] & .655 & --- & --- & $+2.5$ (1.00$_{M}$/1.00) \\
0.6B NoThink-4B Hybrid vs.\ Base & $+0.8$\,[$-1.3,+3.0$] & $+1.2$\,[$-2.2,+4.6$] & 1.00 & --- & --- & $0.0$ (1.00$_{M}$/1.00) \\
0.6B Concise-4B SFT (573) vs.\ Base & $-1.7$\,[$-3.9,+0.4$] & $-3.8$\,[$-6.8,-1.0$] & .193 & --- & --- & $-2.5$ (1.00$_{M}$/1.00) \\
0.6B Samp@4 Exact-RKL (.5h) vs.\ Base & $-28.5$\,[$-30.2,-26.7$] & $-22.7$\,[$-25.6,-19.9$] & $<$.001 & --- & --- & $-11.9$ (.031$_{P}$/1.00) \\
0.6B Samp@4 Exact-RKL (1h) vs.\ Base & $-21.3$\,[$-22.9,-19.6$] & $-19.5$\,[$-22.2,-16.8$] & $<$.001 & --- & --- & $-8.8$ (.062$_{P}$/1.00) \\
0.6B Samp@4 SR-OPD (.5h) vs.\ Base & $-20.0$\,[$-21.6,-18.4$] & $-20.2$\,[$-23.0,-17.5$] & $<$.001 & --- & --- & $-11.3$ (.031$_{P}$/1.00) \\
0.6B Samp@4 Relay Batched-KL vs.\ Base & $-20.9$\,[$-22.4,-19.3$] & $-19.3$\,[$-22.0,-16.6$] & $<$.001 & --- & --- & --- \\
0.6B Samp@4 Relay (legacy) vs.\ Base & $-31.9$\,[$-33.7,-30.0$] & $-23.7$\,[$-26.7,-20.8$] & $<$.001 & --- & --- & $-12.5$ (.031$_{P}$/1.00) \\
0.6B Samp@4 Budget (MATH500) vs.\ Base & --- & $+17.0$\,[$+14.2,+19.8$] & $<$.001 & --- & --- & --- \\
0.6B Samp@4 SelfSup (MATH500) vs.\ Base & --- & $+17.1$\,[$+14.4,+19.9$] & $<$.001 & --- & --- & --- \\
0.6B Samp@4 Vanilla (MATH500) vs.\ Base & --- & $+12.7$\,[$+10.5,+15.0$] & $<$.001 & --- & --- & --- \\
0.6B Samp@4 Budget (GSM8K) vs.\ Base & $+6.8$\,[$+5.4,+8.2$] & --- & --- & --- & --- & --- \\
0.6B Samp@4 SelfSup (GSM8K) vs.\ Base & $+5.0$\,[$+3.5,+6.4$] & --- & --- & --- & --- & --- \\
0.6B Samp@4 Vanilla (GSM8K) vs.\ Base & $+6.7$\,[$+5.4,+7.9$] & --- & --- & --- & --- & --- \\
0.6B Budget (3-sd) vs.\ Base & $+5.5$\,[$+3.5,+7.6$] & $+15.8$\,[$+12.4,+19.3$] & $<$.001 & .002 (2.0) & .010/.073 & $+16.7$ (.002$_{P}$/.096) \\
0.6B SelfSup (3-sd) vs.\ Base & $+4.4$\,[$+2.3,+6.4$] & $+15.6$\,[$+12.3,+18.9$] & $<$.001 & .009 (2.0) & .046/.091 & $+10.0$ (.009$_{P}$/.408) \\
0.6B SelfSup vs.\ Step-76 NoLen (3-sd) & $-0.8$\,[$-2.2,+0.6$] & $+5.3$\,[$+2.9,+7.7$] & $<$.001 & .052 (3.3) & .157/.327 & $+4.2$ (.281$_{P}$/1.00) \\
0.6B Step-76 SelfSup vs.\ NoLen (s777) & $+1.0$\,[$-1.1,+3.2$] & $+6.0$\,[$+2.0,+10.0$] & .074 & --- & --- & $+10.0$ (.125$_{M}$/1.00) \\
0.6B SelfSup (3-sd) vs.\ 50-st NoLen & $+2.1$\,[$+0.2,+4.0$] & $+11.2$\,[$+7.9,+14.5$] & $<$.001 & --- & --- & $+7.5$ (.096$_{P}$/1.00) \\
0.6B Budget vs.\ Vanilla (3-sd) & $0.0$\,[$-1.3,+1.3$] & $+2.5$\,[$+0.1,+4.9$] & .604 & .081 (3.8) & .161/.357 & $+14.2$ ($<$.001$_{P}$/.024) \\
0.6B SelfSup vs.\ Budget (3-sd) & $-1.2$\,[$-2.5,+0.1$] & $-0.2$\,[$-2.4,+2.0$] & 1.00 & .912 (2.7) & .912/.917 & $-6.7$ (.054$_{P}$/1.00) \\
0.6B Budget ($A_{\mathrm{dead}}{=}0$) vs.\ Base & $+3.7$\,[$+1.3,+6.1$] & $+18.2$\,[$+14.2,+22.2$] & $<$.001 & --- & --- & $+15.0$ (.070$_{M}$/1.00) \\
0.6B Budget ($A_{\mathrm{dead}}{=}0$) vs.\ Full & $-1.8$\,[$-3.6,0.0$] & $+2.4$\,[$-0.3,+5.1$] & 1.00 & --- & --- & $-1.7$ (.903$_{P}$/1.00) \\
0.6B Arora (s42) vs.\ Budget (3-sd) & $-2.7$\,[$-4.6,-0.8$] & $+6.4$\,[$+3.3,+9.5$] & .002 & --- & --- & $+0.8$ (1.00$_{P}$/1.00) \\
0.6B ThinkPrune (s42) vs.\ Budget (3-sd) & $+0.2$\,[$-1.5,+2.0$] & $-1.0$\,[$-3.9,+1.9$] & 1.00 & --- & --- & $-1.7$ (.878$_{P}$/1.00) \\
0.6B Dr.\ GRPO (s42) vs.\ Budget (3-sd) & $-2.2$\,[$-4.1,-0.4$] & $-8.4$\,[$-11.7,-5.1$] & $<$.001 & --- & --- & $-14.2$ (.004$_{P}$/.186) \\
0.6B Budget (s42) vs.\ Vanilla (s42) & $-4.3$\,[$-6.5,-2.0$] & $+7.4$\,[$+3.8,+11.0$] & .001 & --- & --- & $+10.0$ (.289$_{M}$/1.00) \\
0.6B Budget vs.\ Exact-RKL (1h) & $+24.6$\,[$+22.2,+27.1$] & $+36.2$\,[$+32.4,+40.0$] & $<$.001 & --- & --- & $+26.7$ ($<$.001$_{P}$/.002) \\
1.7B 8B$\to$1.7B Exact-RKL vs.\ Base & $-8.2$\,[$-10.3,-6.1$] & $-5.6$\,[$-8.4,-2.8$] & .001 & --- & --- & $+2.5$ (1.00$_{M}$/1.00) \\
1.7B 4B$\to$1.7B Exact-RKL (1h) vs.\ Base & $-4.2$\,[$-6.1,-2.2$] & $-1.4$\,[$-4.0,+1.2$] & 1.00 & --- & --- & $+2.5$ (1.00$_{M}$/1.00) \\
1.7B 4B$\to$1.7B SR-OPD (1h) vs.\ Base & $-6.8$\,[$-8.8,-4.8$] & $-1.2$\,[$-3.8,+1.4$] & 1.00 & --- & --- & $0.0$ (1.00$_{M}$/1.00) \\
1.7B Budget (3-sd) vs.\ SR-OPD (.5h) & $+21.0$\,[$+18.8,+23.1$] & $+28.5$\,[$+24.9,+32.3$] & $<$.001 & --- & --- & $+10.8$ (.015$_{P}$/.672) \\
1.7B Budget (3-sd) vs.\ Base & $+17.8$\,[$+15.7,+19.8$] & $+23.9$\,[$+20.5,+27.5$] & $<$.001 & $<$.001 (2.0) & $<$.001/.040 & $+15.8$ (.004$_{P}$/.174) \\
1.7B Budget vs.\ Vanilla (3-sd) & $+5.5$\,[$+4.3,+6.6$] & $+8.7$\,[$+6.7,+10.7$] & $<$.001 & .023 (2.1) & .091/.116 & $+5.0$ (.062$_{P}$/1.00) \\
1.7B Arora (s42) vs.\ Budget (3-sd) & $+0.7$\,[$-0.6,+1.9$] & $+1.1$\,[$-1.3,+3.4$] & 1.00 & --- & --- & $+6.7$ (.125$_{P}$/1.00) \\
1.7B ThinkPrune (s42) vs.\ Budget (3-sd) & $-0.1$\,[$-1.4,+1.2$] & $+0.7$\,[$-1.5,+2.9$] & 1.00 & --- & --- & $+1.7$ (.753$_{P}$/1.00) \\
4B Budget (1h, s42) vs.\ Base 4B & $+12.3$\,[$+10.4,+14.3$] & $+10.4$\,[$+7.4,+13.6$] & $<$.001 & --- & --- & $+2.5$ (1.00$_{M}$/1.00) \\
4B StrongConcise (2h) vs.\ Base 4B & $+20.2$\,[$+18.0,+22.4$] & $+24.0$\,[$+20.2,+27.8$] & $<$.001 & --- & --- & $+5.0$ (.500$_{M}$/1.00) \\
Qwen2.5-7B$\to$1.5B OPD vs.\ Base & $+0.9$\,[$-1.7,+3.6$] & $-6.2$\,[$-10.6,-1.8$] & .121 & --- & --- & $+2.5$ (1.00$_{M}$/1.00) \\
Qwen2.5-1.5B Budget-GRPO vs.\ Base & $+0.5$\,[$-2.0,+3.0$] & $+6.2$\,[$+2.2,+10.2$] & .069 & --- & --- & $+2.5$ (1.00$_{M}$/1.00) \\
0.6B Budget ($A_{\mathrm{dead}}{=}0$, 76-st) vs.\ Base & $+7.2$\,[$+4.8,+9.6$] & $+18.8$\,[$+14.8,+22.8$] & $<$.001 & --- & --- & $+22.5$ (.004$_{M}$/.184) \\
0.6B Budget ($A_{\mathrm{dead}}{=}0$ vs.\ Full, 76-st) & $+3.4$\,[$+1.3,+5.5$] & $-0.8$\,[$-4.2,+2.8$] & 1.00 & --- & --- & $+10.0$ (.289$_{M}$/1.00) \\
0.6B Budget ($L_{\min}{=}0$ vs.\ Full, 76-st) & $+1.6$\,[$-0.5,+3.7$] & $-0.2$\,[$-3.6,+3.2$] & 1.00 & --- & --- & $+5.0$ (.625$_{M}$/1.00) \\
\bottomrule
\end{tabular}
\caption{\textbf{Two-Tier Paired Statistical Inference Part A: Math Reasoning ($@2048$, Zero Omitted Family Members).}
\emph{Item tier} ($\Delta$, $95\%$ CI, $p_{\text{H}}$): $100{,}000$-resample paired percentile bootstrap / sign-flip permutation (Phipson--Smyth $+1$; log-space exact McNemar $p_{\text{M}}$ on binary AMC23) with Holm FWER across all $m{=}56$ MATH-500 and $m{=}51$ AMC23 tests (item uncertainty only).
\emph{Seed \& Crossed-RE tiers} ($p_{\text{W}}$, $df_{\text{W}}$, $p_{\text{W,H}}$, $p_{\text{CRE,H}}$): textbook unpaired Welch $t$-test across confirmation seeds \texttt{777, 1024, 3407} ($df{=}2$ vs.\ frozen base) and non-negative clamped crossed-RE variance floor (26/42 cells clamped, not exact REML; conservative $df{=}2$: 1.7B Budget vs.\ Base clears $p_{\text{CRE,H}}{=}.040$, while 0.6B Budget $.073$ and SelfSup $.091$ miss $.05$; AMC23 $\ge .681$).
Under bounded independent-MS Welch--Satterthwaite $df_{\mathrm{WS}}$ (never dropping seed variance from the denominator; JSON), 0.6B Budget ($df_{\mathrm{WS}}{=}90.8$), SelfSup ($7.9$), 1.7B Budget ($486.0$) vs.\ Base ($p_{\mathrm{WS,H}}{\le}.0004$) and 1.7B Budget vs.\ Vanilla ($df_{\mathrm{WS}}{=}2.9$, $p_{\mathrm{WS,H}}{=}.047$) clear $.05$, while SelfSup vs.\ Step-76 NoLen ($df_{\mathrm{WS}}{=}4.3$, $p_{\mathrm{WS,H}}{=}.138$) remains non-significant.}
\label{tab:bootstrap_math}
\end{table*}
}

\newcommand{\TableBootstrapOOD}{%
\begin{table*}[p]
\centering
\scriptsize
\setlength{\tabcolsep}{0.9pt}
\renewcommand{\arraystretch}{1.00}
\begin{tabular}{@{}l c c c c c c c@{}}
\toprule
\textbf{Paired Comparison ($@2048$, OOD NI)} & \textbf{IFEval} $\Delta$\,[95\% CI] & \textbf{IFE $p_{\text{NI}}$/$p_{\text{H}}$} & \textbf{IFE $p_{\text{W}}$/$p_{\text{W,H}}$} & \textbf{IFBench} $\Delta$\,[95\% CI] & \textbf{IFB $p_{\text{NI}}$/$p_{\text{H}}$} & \textbf{IFB $p_{\text{W}}$/$p_{\text{W,H}}$} & \textbf{IFB$^{1.8}$} \\
\midrule
0.6B Exact-RKL (1h) vs.\ Base & $-8.1$\,[$-12.2,-4.3$] & .994/1.00 & --- & $-4.7$\,[$-8.3,-1.0$] & .829/1.00 & --- & 1.00 \\
0.6B Exact-RKL (2h) vs.\ Base & $-7.4$\,[$-11.5,-3.3$] & .981/1.00 & --- & $-6.0$\,[$-10.0,-2.0$] & .938/1.00 & --- & 1.00 \\
0.6B Exact-RKL ($L_{\max}{=}2560$) vs.\ Base & $-9.6$\,[$-13.9,-5.6$] & .999/1.00 & --- & $-6.0$\,[$-9.7,-2.3$] & .959/1.00 & --- & 1.00 \\
0.6B Exact-RKL (LR 2e-6, KL .10) vs.\ Base & $-2.2$\,[$-5.9,+1.5$] & .333/1.00 & --- & --- & --- & --- & --- \\
0.6B Forward-KL GKD (1h) vs.\ Base & $-5.6$\,[$-9.6,-1.5$] & .886/1.00 & --- & $-5.0$\,[$-9.0,-1.0$] & .852/1.00 & --- & 1.00 \\
0.6B JSD GKD (1h) vs.\ Base & $-7.6$\,[$-11.7,-3.5$] & .985/1.00 & --- & $-0.3$\,[$-4.3,+3.7$] & .103/1.00 & --- & 1.00 \\
0.6B Closure-Filtered OPD (1h) vs.\ Base & $-2.4$\,[$-6.5,+1.7$] & .377/1.00 & --- & $-2.7$\,[$-6.3,+1.0$] & .464/1.00 & --- & 1.00 \\
0.6B Stop-Shield (Excess-f64) vs.\ Base & $-8.1$\,[$-12.4,-4.1$] & .992/1.00 & --- & $-3.7$\,[$-7.7,0.0$] & .664/1.00 & --- & 1.00 \\
0.6B Stop-Shield (Pre-fix Prob) vs.\ Base & $-7.0$\,[$-11.3,-2.8$] & .969/1.00 & --- & $-7.0$\,[$-11.0,-3.0$] & .983/1.00 & --- & 1.00 \\
0.6B Stop-Shield (Logit, leg.) vs.\ Base & $-10.9$\,[$-15.0,-7.0$] & 1.00/1.00 & --- & $-3.3$\,[$-7.3,+0.7$] & .594/1.00 & --- & 1.00 \\
0.6B SR-OPD (1h, KL) vs.\ Base & $-5.2$\,[$-9.2,-1.3$] & .854/1.00 & --- & $-6.0$\,[$-9.7,-2.3$] & .953/1.00 & --- & 1.00 \\
0.6B Relay-OPD (Batched KL) vs.\ Base & $-8.3$\,[$-12.4,-4.3$] & .995/1.00 & --- & $-4.3$\,[$-8.3,-0.3$] & .771/1.00 & --- & 1.00 \\
0.6B Relay-OPD (legacy no-KL) vs.\ Base & $-7.0$\,[$-10.9,-3.1$] & .977/1.00 & --- & $-7.0$\,[$-11.0,-3.3$] & .984/1.00 & --- & 1.00 \\
0.6B Concise-4B OPD (1h) vs.\ Base & $-5.9$\,[$-10.2,-1.7$] & .909/1.00 & --- & $-3.0$\,[$-7.0,+1.0$] & .529/1.00 & --- & 1.00 \\
0.6B StrongConcise-4B OPD (1h) vs.\ Base & $-6.3$\,[$-10.2,-2.4$] & .946/1.00 & --- & $-3.0$\,[$-6.7,+0.7$] & .534/1.00 & --- & 1.00 \\
0.6B Budget-Shaped OPD vs.\ Base & $-4.1$\,[$-8.0,-0.2$] & .693/1.00 & --- & $-4.0$\,[$-8.0,0.0$] & .716/1.00 & --- & 1.00 \\
0.6B Pure NoThink-4B (0 RL) vs.\ Base & $-1.5$\,[$-5.0,+2.0$] & .193/1.00 & --- & $+0.3$\,[$-3.7,+4.3$] & .055/1.00 & --- & 1.00 \\
0.6B NoThink-4B Hybrid vs.\ Base & $+0.2$\,[$-3.7,+4.1$] & .054/1.00 & --- & $+1.0$\,[$-3.0,+5.0$] & .030/.901 & --- & 1.00 \\
0.6B Concise-4B SFT (573) vs.\ Base & $+2.2$\,[$-1.3,+5.7$] & .002/.055 & --- & $0.0$\,[$-4.0,+4.0$] & .079/1.00 & --- & 1.00 \\
0.6B Budget (3-sd) vs.\ Base & $+0.6$\,[$-2.6,+3.7$] & .014/.367 & .021/.073 & $+2.8$\,[$-0.6,+6.2$] & $<$.001/.021 & $<$.001/.001 & .174 \\
0.6B SelfSup (3-sd) vs.\ Base & $+2.0$\,[$-1.0,+5.0$] & $<$.001/.021 & .006/.033 & $+1.4$\,[$-1.7,+4.7$] & .003/.134 & .009/.043 & .818 \\
0.6B SelfSup vs.\ Step-76 NoLen (3-sd) & $+1.7$\,[$-0.3,+3.7$] & $<$.001/$<$.001 & .001/.010 & $0.0$\,[$-1.9,+1.8$] & $<$.001/.037 & .010/.043 & 1.00 \\
0.6B Step-76 SelfSup vs.\ NoLen (s777) & $+1.9$\,[$-1.3,+5.0$] & .002/.054 & --- & --- & --- & --- & --- \\
0.6B SelfSup (3-sd) vs.\ 50-st NoLen & $+2.5$\,[$-0.4,+5.5$] & $<$.001/.004 & --- & $+0.1$\,[$-2.9,+3.0$] & .022/.671 & --- & 1.00 \\
0.6B Budget vs.\ Vanilla (3-sd) & $-1.1$\,[$-3.1,+1.0$] & .032/.711 & .076/.076 & $+0.1$\,[$-2.1,+2.3$] & .004/.149 & .077/.100 & 1.00 \\
0.6B SelfSup vs.\ Budget (3-sd) & $+1.4$\,[$-0.5,+3.3$] & $<$.001/$<$.001 & .005/.033 & $-1.3$\,[$-3.6,+0.8$] & .072/1.00 & .050/.100 & 1.00 \\
0.6B Budget ($A_{\mathrm{dead}}{=}0$) vs.\ Base & $+1.1$\,[$-2.6,+4.8$] & .013/.359 & --- & $+0.3$\,[$-3.3,+4.0$] & .049/1.00 & --- & 1.00 \\
0.6B Budget ($A_{\mathrm{dead}}{=}0$) vs.\ Full & $+0.6$\,[$-2.2,+3.3$] & .005/.163 & --- & $-2.4$\,[$-5.4,+0.6$] & .373/1.00 & --- & 1.00 \\
0.6B Arora (s42) vs.\ Budget (3-sd) & $+1.1$\,[$-1.7,+4.0$] & .003/.086 & --- & $+0.2$\,[$-3.2,+3.8$] & .038/1.00 & --- & 1.00 \\
0.6B ThinkPrune (s42) vs.\ Budget (3-sd) & $+0.2$\,[$-2.5,+3.0$] & .011/.312 & --- & $-2.4$\,[$-5.3,+0.4$] & .368/1.00 & --- & 1.00 \\
0.6B Dr.\ GRPO (s42) vs.\ Budget (3-sd) & $+0.4$\,[$-2.8,+3.5$] & .018/.438 & --- & $-1.4$\,[$-4.7,+1.8$] & .181/1.00 & --- & 1.00 \\
0.6B Budget (s42) vs.\ Vanilla (s42) & $+1.7$\,[$-1.7,+5.2$] & .003/.114 & --- & $-2.3$\,[$-6.3,+1.3$] & .398/1.00 & --- & 1.00 \\
0.6B Budget vs.\ Exact-RKL (1h) & $+8.7$\,[$+5.1,+12.3$] & $<$.001/$<$.001 & --- & $+7.4$\,[$+3.8,+11.1$] & $<$.001/$<$.001 & --- & $<$.001 \\
1.7B 8B$\to$1.7B Exact-RKL vs.\ Base & $+0.6$\,[$-2.8,+3.9$] & .015/.369 & --- & $+0.7$\,[$-2.7,+4.0$] & .019/.620 & --- & 1.00 \\
1.7B 4B$\to$1.7B Exact-RKL (1h) vs.\ Base & $0.0$\,[$-3.1,+3.1$] & .030/.698 & --- & $-0.7$\,[$-3.7,+2.3$] & .071/1.00 & --- & 1.00 \\
1.7B 4B$\to$1.7B SR-OPD (1h) vs.\ Base & $-1.5$\,[$-5.0,+2.0$] & .188/1.00 & --- & $-1.3$\,[$-4.7,+2.0$] & .188/1.00 & --- & 1.00 \\
1.7B Budget (3-sd) vs.\ SR-OPD (.5h) & $+4.5$\,[$+1.5,+7.6$] & $<$.001/$<$.001 & --- & $+3.4$\,[$+0.7,+6.3$] & $<$.001/$<$.001 & --- & .005 \\
1.7B Budget (3-sd) vs.\ Base & $+1.9$\,[$-1.1,+4.9$] & $<$.001/.026 & .018/.073 & $+0.4$\,[$-2.6,+3.3$] & .013/.445 & $<$.001/.003 & 1.00 \\
1.7B Budget vs.\ Vanilla (3-sd) & $+0.8$\,[$-1.2,+2.8$] & $<$.001/.006 & .019/.073 & $-0.6$\,[$-2.8,+1.7$] & .019/.613 & .009/.043 & 1.00 \\
1.7B Arora (s42) vs.\ Budget (3-sd) & $+0.5$\,[$-2.4,+3.4$] & .009/.278 & --- & $+0.2$\,[$-2.8,+3.2$] & .018/.605 & --- & 1.00 \\
1.7B ThinkPrune (s42) vs.\ Budget (3-sd) & $+2.2$\,[$-0.6,+4.9$] & $<$.001/.003 & --- & $+0.6$\,[$-2.1,+3.3$] & .005/.187 & --- & 1.00 \\
4B Budget (1h, s42) vs.\ Base 4B & $+0.9$\,[$-2.0,+3.9$] & .005/.163 & --- & $+0.3$\,[$-3.7,+4.3$] & .053/1.00 & --- & 1.00 \\
4B StrongConcise (2h) vs.\ Base 4B & $+2.4$\,[$-0.7,+5.6$] & $<$.001/.015 & --- & $+1.7$\,[$-2.3,+5.7$] & .011/.388 & --- & 1.00 \\
0.6B Budget ($A_{\mathrm{dead}}{=}0$, 76-st) vs.\ Base & $+1.3$\,[$-2.2,+5.0$] & .009/.278 & --- & $+1.7$\,[$-2.3,+5.7$] & .010/.388 & --- & 1.00 \\
0.6B Budget ($A_{\mathrm{dead}}{=}0$ vs.\ Full, 76-st) & $-0.2$\,[$-3.3,+3.0$] & .036/.764 & --- & $0.0$\,[$-4.0,+4.0$] & .083/1.00 & --- & 1.00 \\
0.6B Budget ($L_{\min}{=}0$ vs.\ Full, 76-st) & $-2.0$\,[$-5.4,+1.3$] & .272/1.00 & --- & $+0.3$\,[$-3.7,+4.3$] & .054/1.00 & --- & 1.00 \\
\bottomrule
\end{tabular}
\caption{\textbf{Two-Tier Statistical Inference Part B: OOD One-Sided Non-Inferiority ($@2048$, Zero Omitted Family Members).}
\emph{Item tier}: percentile paired bootstrap one-sided NI ($H_0{:}\;\Delta \le -3.0$\,pp, $+1/(B{+}1)$ MC floor, aligned with $90\%$ percentile CI; tests non-inferiority, not superiority) with Holm FWER across all $m{=}46$ IFEval and $m{=}44$ IFBench tests (including all three \textsc{SelfSup NoLen} IFBench seeds).
\emph{Seed tier}: unpaired Welch one-sided NI ($p_{\text{W,NI}}$) and seed-level Holm ($p_{\text{W,NI,H}}$; $m{=}7$ on both IFEval and IFBench; zero arms pass the joint item$+$seed gate at $-1.8$\,pp).
\emph{Crossed-RE sensitivity} (non-negative clamped variance floor, 26/42 cells clamped): at conservative $df{=}2$, \textsc{SelfSup 0.6B} IFEval NI has $\mathrm{SE}_{\mathrm{tot}}{=}1.53$\,pp ($p{=}.042$, Holm $.208$) and \textsc{Budget 1.7B} has $1.67$\,pp ($p{=}.049$, Holm $.208$); under bounded independent-MS Satterthwaite $df_{\mathrm{WS}}$, \textsc{SelfSup 0.6B} ($df_{\mathrm{WS}}{=}105.5$, $p_{\mathrm{WS,H}}{=}.005$), \textsc{Budget 1.7B} ($17.8$, $.020$), and \textsc{Budget 0.6B} ($41.6$, $.050$) clear $.05$ on IFEval NI.}
\label{tab:bootstrap_ood}
\end{table*}
}

\newcommand{\TableCostLedger}{%
\begin{table*}[p]
\centering
\scriptsize
\setlength{\tabcolsep}{1.9pt}
\renewcommand{\arraystretch}{1.01}
\begin{tabular}{@{}l r r r r r r r r r r@{}}
\toprule
\textbf{Training Arm} & \textbf{Steps} & \textbf{Acc$\cdot$h} & \textbf{Teacher Tok} & \textbf{Student Tok} & \textbf{$P_{50}$} & \textbf{CleanM} & \textbf{$P_{90}$} & \textbf{$P_{99}$} & \textbf{Max} & \textbf{Spk} \\
\midrule
Exact-RKL OPD (0.6B, 0.5h) & 52 & 0.506 & 650,749 & 612,207 & 33.51 & 33.88 & 33.91 & 38.64 & 38.97 & 0 \\
SR-OPD (0.6B, 0.5h) & 48 & 0.503 & 162,725 & 2,238,001 & 35.95 & 36.51 & 37.57 & 43.81 & 44.39 & 0 \\
Exact-RKL OPD (0.6B, 1h, KL) & 109 & 1.006 & 1,356,053 & 1,274,785 & 32.42 & 32.67 & 33.08 & 37.24 & 38.44 & 0 \\
Exact-RKL OPD (+1h res., lr 6e-6) & 104 & 1.001 & 1,289,839 & 1,211,828 & 33.59 & 34.06 & 35.22 & 39.40 & 40.73 & 0 \\
Exact-RKL ($L_{\max}{=}2560$, 1h) & 65 & 1.011 & 1,169,066 & 1,120,871 & 54.12 & 54.45 & 54.84 & 59.58 & 59.93 & 0 \\
Exact-RKL (LR 2e-6, KL .10, 0.5h) & 51 & 0.510 & 572,662 & 534,905 & 34.31 & 34.80 & 36.24 & 39.58 & 40.04 & 0 \\
Forward-KL GKD (0.6B, 1h) & 106 & 1.009 & 1,328,054 & 1,248,829 & 33.48 & 33.65 & 34.23 & 38.54 & 39.46 & 0 \\
JSD GKD (0.6B, 1h) & 105 & 1.000 & 1,295,125 & 1,216,521 & 33.43 & 33.70 & 34.31 & 38.88 & 39.12 & 0 \\
Closure-Filtered OPD (0.6B, 1h) & 107 & 1.006 & 286,333 & 1,249,307 & 33.08 & 33.27 & 33.76 & 39.03 & 39.58 & 0 \\
Stop-Shield (Excess-f64, 1h) & 102 & 1.002 & 1,271,944 & 1,195,486 & 34.48 & 34.75 & 35.16 & 39.87 & 40.27 & 0 \\
Stop-Shield (Pre-fix Prob, 1h) & 103 & 1.001 & 1,280,457 & 1,203,197 & 34.15 & 34.40 & 34.87 & 38.98 & 40.19 & 0 \\
SR-OPD (0.6B, 1h, KL) & 85 & 1.004 & 320,455 & 5,941,894 & 40.93 & 41.87 & 45.12 & 52.15 & 55.00 & 0 \\
Relay-OPD (Batched KL, 1h) & 110 & 1.008 & 1,128,593 & 612,613 & 31.02 & 32.43 & 35.57 & 40.77 & 61.57 & 0 \\
StrongConcise-4B OPD (1h) & 105 & 1.009 & 1,102,345 & 1,023,741 & 33.82 & 34.03 & 34.35 & 38.52 & 38.98 & 0 \\
Pure NoThink-4B (0 RL, 1h) & 105 & 1.006 & 161,616 & 1,069,707 & 33.70 & 33.92 & 34.62 & 38.42 & 38.69 & 0 \\
Concise-4B SFT (0.6B, 1h)$^\dagger$ & 117 & 1.000 & 2,734,229 & 0 & 0.80 & 0.80 & 1.18 & 1.30 & 1.33 & 0 \\
Dr.\ GRPO (0.6B, 1h, s42) & 81 & 1.005 & 0 & 4,474,778 & 43.17 & 43.94 & 46.43 & 55.78 & 56.25 & 0 \\
Arora \& Zanette (0.6B, 1h, s42) & 77 & 1.002 & 0 & 2,892,048 & 45.36 & 46.06 & 48.76 & 58.40 & 58.57 & 0 \\
ThinkPrune (0.6B, 1h, s42) & 137 & 1.002 & 0 & 5,368,744 & 25.55 & 26.02 & 28.01 & 35.10 & 36.20 & 0 \\
Budget-GRPO ($A_{\mathrm{dead}}{=}0$, 1h) & 49 & 1.018 & 0 & 2,245,185 & 72.19 & 72.08 & 74.88 & 84.98 & 87.33 & 0 \\
SelfSup NoLen (76-st, 1.50h, s777) & 76 & 1.504 & 0 & 4,154,630 & 69.59 & 69.53 & 71.66 & 86.99 & 95.85 & 0 \\
SelfSup NoLen (50-st, 1h, s42) & 50 & 1.006 & 0 & 2,843,939 & 69.44 & 69.98 & 73.07 & 82.26 & 84.45 & 0 \\
Budget-GRPO (0.6B, 1h, s777) & 75 & 1.002 & 0 & 3,479,323 & 46.61 & 47.29 & 49.91 & 62.37 & 62.49 & 0 \\
SelfSup-Budget (0.6B, 1h, s1024) & 76 & 1.003 & 0 & 3,428,069 & 45.93 & 46.67 & 48.75 & 61.01 & 62.77 & 0 \\
Vanilla-GRPO (0.6B, 1h, s777) & 81 & 1.004 & 0 & 4,459,398 & 43.17 & 43.86 & 46.35 & 58.42 & 58.60 & 0 \\
Exact-RKL (8B$\to$1.7B, 1h) & 107 & 1.005 & 981,911 & 922,034 & 33.01 & 33.26 & 33.50 & 37.61 & 38.50 & 0 \\
Exact-RKL (4B$\to$1.7B, 1h) & 109 & 1.006 & 994,582 & 933,696 & 32.46 & 32.70 & 32.90 & 37.15 & 38.39 & 0 \\
Arora \& Zanette (1.7B, 1h) & 100 & 1.002 & 0 & 2,957,586 & 35.24 & 35.49 & 36.68 & 41.61 & 42.12 & 0 \\
ThinkPrune (1.7B, 1h) & 160 & 1.004 & 0 & 3,646,699 & 22.17 & 22.34 & 23.17 & 26.15 & 26.74 & 0 \\
Budget-GRPO (1.7B, 1h, s777) & 97 & 1.008 & 0 & 2,978,517 & 36.54 & 36.76 & 37.52 & 45.64 & 48.32 & 0 \\
Vanilla-GRPO (1.7B, 1h, s777) & 106 & 1.003 & 0 & 3,429,117 & 33.20 & 33.51 & 34.70 & 43.21 & 45.69 & 0 \\
Budget-GRPO (4B, 1h, s42) & 77 & 1.014 & 0 & 1,616,725 & 46.33 & 46.66 & 48.02 & 54.26 & 57.25 & 0 \\
StrongConcise-4B (+1h, lr 5e-6) & 78 & 1.004 & 0 & 1,424,234 & 45.85 & 45.56 & 47.21 & 53.36 & 56.06 & 0 \\
Qwen2.5-7B$\to$1.5B OPD (0.5h) & 125 & 0.500 & 371,565 & 263,587 & 13.37 & 13.35 & 19.78 & 28.95 & 40.97 & 3 \\
Qwen2.5-1.5B Budget-GRPO (0.5h) & 100 & 0.502 & 0 & 851,329 & 17.20 & 17.25 & 22.80 & 35.06 & 36.89 & 2 \\
\bottomrule
\end{tabular}
\caption{\textbf{Full-Chain Wall-Clock Compute, Token Volume, and Steady-State Step-Latency Ledger (35 Representative Trained Runs; Full 79 Trained-Run Ledger in \nolinkurl{master_audit.json}).}
All runs executed on one high-memory accelerator in \texttt{bf16}; spike threshold $\tau = \max(2.0\,P_{50},\, P_{50}+5.0\text{s})$ (Qwen3 runs have $0$ spikes; Qwen2.5 runs logged $2$ and $3$ spikes).
$^\dagger$\textsc{Concise-4B SFT} spent $3505.7$\,s ($97.4\%$) generating $573$ verified traces and $92.7$\,s ($2.6\%$) on updates (excluding $1.014$\,Acc$\cdot$h pre-compression).
Logged compute across all 103 audited runs is \textbf{391.64\,Acc$\cdot$h} (76.68 train $+$ 312.34 eval $+$ 2.62 diagnostic; plus 0.87 drift audit, 2.05 deduplicated redundant Samp@4 eval, and 14.62 aborted/legacy debug runs $= 409.18$\,Acc$\cdot$h logged total; 5 interrupted partial GSM8K evals and legacy \nolinkurl{hazard_0p6b.json} had unlogged wall clocks and are explicitly flagged in \nolinkurl{master_audit.json}).}
\label{tab:cost}
\end{table*}
}

\newcommand{\TablePerSeed}{%
\begin{table*}[p]
\centering
\scriptsize
\setlength{\tabcolsep}{2.0pt}
\renewcommand{\arraystretch}{1.01}
\begin{tabular}{@{}l c c c c c c c r@{}}
\toprule
\textbf{Method Family} & \textbf{Seed} & \textbf{GSM8K} & \textbf{MATH-500} & \textbf{Minerva-272} & \textbf{AMC23-40} & \textbf{IFEval} & \textbf{IFBench} & \textbf{CAcc} \\
 & & \tiny{$1\text{k}/2\text{k}/4\text{k}$} & \tiny{$1\text{k}/2\text{k}/4\text{k}$} & \tiny{$1\text{k}/2\text{k}/4\text{k}$} & \tiny{$1\text{k}/2\text{k}/4\text{k}$} & \tiny{$2\text{k}/4\text{k}$} & \tiny{$2\text{k}/4\text{k}$} & \tiny{M@$2$k} \\
\midrule
Budget-GRPO 0.6B (dev) & 42 & 67.6/69.3/70.1 & 35.6/52.8/58.4 & 10.3/14.3/15.4 & 12.5/37.5/47.5 & 57.9/58.0 & 17.3/17.7 & 71.0\% \\
Budget-GRPO 0.6B (repl.) & 42 & 69.5/73.2/74.5 & 28.6/48.8/57.6 & 12.1/17.3/19.5 & 12.5/22.5/40.0 & 56.6/57.1 & 22.0/22.7 & 72.4\% \\
Budget-GRPO 0.6B & 777 & 71.0/73.5/74.1 & 33.4/50.2/58.0 & 12.1/14.7/15.8 & 12.5/35.0/40.0 & 55.6/56.0 & 21.0/21.7 & 70.1\% \\
Budget-GRPO 0.6B & 1024 & 70.3/72.3/73.2 & 34.0/49.4/55.4 & 9.2/14.0/15.4 & 12.5/32.5/40.0 & 58.0/58.6 & 21.3/21.7 & 72.2\% \\
Budget-GRPO 0.6B & 3407 & 67.4/71.2/72.0 & 29.4/48.0/55.6 & 9.2/12.5/15.1 & 10.0/20.0/30.0 & 57.7/57.7 & 21.0/21.3 & 70.6\% \\
SelfSup-Budget 0.6B (dev) & 42 & 66.0/71.2/72.0 & 27.8/47.0/55.4 & 8.1/14.3/16.2 & 7.5/20.0/37.5 & 58.4/58.6 & 21.0/21.3 & 70.4\% \\
SelfSup-Budget 0.6B (76-st repl.) & 777 & 67.5/73.4/74.8 & 26.8/48.2/57.0 & 8.5/13.2/14.3 & 7.5/25.0/30.0 & 58.0/58.6 & --- & 73.7\% \\
SelfSup-Budget 0.6B & 777 & 68.2/71.5/72.4 & 31.8/49.4/54.0 & 9.9/13.2/15.8 & 10.0/25.0/30.0 & 58.4/58.6 & 20.7/20.7 & 72.0\% \\
SelfSup-Budget 0.6B & 1024 & 69.1/71.2/71.6 & 32.6/51.4/56.0 & 11.4/14.7/15.8 & 10.0/25.0/35.0 & 59.5/59.9 & 20.0/20.0 & 69.7\% \\
SelfSup-Budget 0.6B & 3407 & 64.3/70.8/72.8 & 26.0/46.2/54.8 & 8.5/14.3/15.8 & 7.5/17.5/27.5 & 57.7/57.3 & 18.7/18.7 & 72.2\% \\
SelfSup NoLen (76-st, 1.50h) & 777 & 63.2/72.4/74.5 & 21.2/42.2/55.0 & 6.3/10.7/15.1 & 7.5/15.0/32.5 & 56.2/56.9 & 20.3/20.3 & 74.6\% \\
SelfSup NoLen (76-st, 1.50h) & 1024 & 59.1/72.0/75.1 & 18.8/45.4/58.8 & 4.4/11.0/16.5 & 7.5/22.5/32.5 & 57.7/57.7 & 19.3/20.0 & 76.7\% \\
SelfSup NoLen (76-st, 1.50h) & 3407 & 62.4/71.6/74.2 & 21.6/43.6/54.2 & 5.5/11.8/15.1 & 10.0/17.5/32.5 & 56.6/56.8 & 19.7/20.0 & 72.0\% \\
Vanilla-GRPO 0.6B (dev) & 42 & 63.0/73.5/75.8 & 21.0/45.4/56.8 & 4.0/12.5/15.8 & 2.5/27.5/37.5 & 56.2/56.8 & 19.7/20.0 & 73.9\% \\
Vanilla-GRPO 0.6B & 777 & 62.8/71.7/73.8 & 23.4/48.0/59.2 & 7.7/15.1/18.4 & 7.5/17.5/32.5 & 59.7/59.9 & 23.0/23.7 & 78.7\% \\
Vanilla-GRPO 0.6B & 1024 & 63.6/73.3/75.4 & 20.6/47.0/56.6 & 7.4/13.6/17.3 & 10.0/10.0/22.5 & 57.9/58.0 & 21.7/21.7 & 79.4\% \\
Vanilla-GRPO 0.6B & 3407 & 63.1/72.0/74.8 & 22.8/45.2/59.0 & 7.0/13.6/15.4 & 7.5/17.5/40.0 & 56.9/57.3 & 18.3/18.7 & 73.1\% \\
Budget-GRPO 1.7B (dev) & 42 & 62.9/83.1/89.0 & 12.8/44.6/65.6 & 5.2/17.3/24.3 & 0.0/20.0/45.0 & 68.6/70.4 & 18.0/19.3 & 75.3\% \\
Budget-GRPO 1.7B & 777 & 58.0/82.7/88.5 & 10.0/41.8/65.6 & 5.2/16.2/23.9 & 2.5/20.0/45.0 & 65.1/67.3 & 18.3/19.7 & 72.3\% \\
Budget-GRPO 1.7B & 1024 & 55.9/82.1/88.0 & 8.8/42.2/63.6 & 4.0/15.8/23.5 & 0.0/17.5/42.5 & 68.4/70.8 & 18.7/19.3 & 74.0\% \\
Budget-GRPO 1.7B & 3407 & 61.2/82.5/87.7 & 10.2/42.4/63.6 & 5.9/16.2/23.5 & 2.5/17.5/40.0 & 66.9/69.3 & 18.3/19.0 & 73.6\% \\
Vanilla-GRPO 1.7B (dev) & 42 & 48.1/78.0/87.3 & 5.6/34.4/63.8 & 2.2/13.6/21.0 & 0.0/12.5/40.0 & 66.7/69.0 & 19.0/21.0 & 70.5\% \\
Vanilla-GRPO 1.7B & 777 & 40.4/75.2/86.8 & 4.2/32.4/58.0 & 1.5/12.5/21.0 & 0.0/15.0/30.0 & 65.1/67.8 & 19.0/19.7 & 71.4\% \\
Vanilla-GRPO 1.7B & 1024 & 40.3/76.7/87.6 & 4.8/31.8/59.4 & 2.2/12.5/19.1 & 0.0/12.5/42.5 & 67.3/68.6 & 18.3/20.7 & 69.1\% \\
Vanilla-GRPO 1.7B & 3407 & 47.5/79.1/87.0 & 4.4/36.2/61.0 & 1.8/14.3/22.1 & 0.0/12.5/40.0 & 65.6/67.8 & 19.7/21.0 & 73.9\% \\
\midrule
\multicolumn{9}{l}{\textit{\textbf{Full-Disclosure Auxiliary \& Historical Runs} (included in cumulative compute ledger)}} \\
Small Concise-4B SFT (0.615h)$^*$ & 42 & 29.2/57.3/66.3 & 2.8/22.2/39.8 & 0.4/5.5/9.9 & 0.0/7.5/27.5 & 55.5/56.0 & 17.0/17.3 & 68.9\% \\
CrossMode Budget-GRPO (1.7B, 1h)$^*$ & 42 & 47.5/77.1/86.0 & 6.6/34.2/61.0 & --- & --- & 66.0/68.4 & 17.7/19.3 & 71.3\% \\
Legacy Relay-OPD (0.6B, no KL) & 42 & 6.9/34.9/52.4 & 0.4/9.4/32.6 & 0.0/4.0/7.4 & 0.0/0.0/20.0 & 49.5/50.7 & 11.3/12.3 & 56.6\% \\
Legacy Logit Stop-Shield (0.6B, 1h) & 42 & 11.8/46.6/64.8 & 0.4/13.8/37.0 & 0.0/2.2/6.3 & 0.0/2.5/15.0 & 45.7/46.4 & 15.0/15.0 & 63.9\% \\
50-Step SelfSup NoLen TTRL (0.6B) & 42 & 55.4/69.1/72.9 & 15.6/37.8/51.0 & 4.0/9.9/14.0 & 7.5/15.0/25.0 & 56.0/56.0 & 19.7/20.0 & 73.5\% \\
StrongConcise-4B OPD (+1h, GSM only) & 42 & 53.7/69.7/73.6 & --- & --- & --- & --- & --- & --- \\
\bottomrule
\end{tabular}
\caption{\textbf{Complete Per-Seed Breakdown and Full-Disclosure Auxiliary Runs.}
$^*$Early small-sample Concise-4B SFT ($0.615$\,Acc$\cdot$h) and 1.7B CrossMode Budget-GRPO disclosed alongside legacy unanchored Relay-OPD, logit Stop-Shield, 50-step SelfSup NoLen TTRL, and partial 2h StrongConcise-4B OPD.}
\label{tab:seeds}
\end{table*}
}

\newcommand{\TableCrossGen}{%
\begin{table*}[t]
\centering
\scriptsize
\setlength{\tabcolsep}{2.4pt}
\renewcommand{\arraystretch}{1.03}
\begin{tabular}{@{}l c c c c r r r@{}}
\toprule
\textbf{Non-Thinking Teacher Control (Qwen2.5-1.5B-Instruct)} & \textbf{GSM8K} & \textbf{MATH-500} & \textbf{Minerva-272} & \textbf{AMC23-40} & \textbf{Uncl} & \textbf{CAcc} & \textbf{Tok} \\
 & \tiny{$1\text{k}/2\text{k}/4\text{k}$} & \tiny{$1\text{k}/2\text{k}/4\text{k}$} & \tiny{$1\text{k}/2\text{k}/4\text{k}$} & \tiny{$1\text{k}/2\text{k}/4\text{k}$} & \tiny{M@$2$k} & \tiny{M@$2$k} & \tiny{M@$4$k} \\
\midrule
Base Qwen2.5-1.5B-Instruct (prompted \texttt{<think>}) & 66.9/66.9/66.9 & 33.8/34.2/34.2 & 8.5/8.5/8.5 & 17.5/15.0/15.0 & 12.6\% & 39.1\% & 548.5 \\
Exact-RKL OPD (Qwen2.5-7B-Inst.$\to$1.5B, 0.5h) & 67.9/67.9/67.9 & 28.0/28.0/28.0 & 9.2/9.2/9.2 & 15.0/17.5/17.5 & 41.2\% & 47.6\% & 519.4 \\
Budget-GRPO (Qwen2.5-1.5B, 0.5h) & 67.4/67.5/67.4 & 40.0/40.4/40.4 & 9.9/9.9/9.9 & 20.0/17.5/17.5 & 0.6\% & 40.6\% & 535.6 \\
\bottomrule
\end{tabular}
\caption{\textbf{Cross-Generation Non-Thinking-Teacher Negative Control (Qwen2.5-7B-Instruct $\to$ Qwen2.5-1.5B-Instruct).}
Because Qwen2.5-7B-Instruct is a non-thinking model, OPD \emph{shortens} MATH-500$@4\text{k}$ outputs ($548.5\to 519.4$ tokens) with budget-flat unclosed rates ($41.4/41.2/41.2\%$ across $@1\text{k}/2\text{k}/4\text{k}$) and slight GSM8K/Minerva/AMC23 gains: format-tag dropping / premature EOS rather than finite-budget overthinking exhaustion.}
\label{tab:crossgen}
\end{table*}
}

\title{Overthinking Contagion Collapse: Finite-Budget Thinking-Mode Distillation Failure and Zero-Teacher RL Recovery}

\hypersetup{pdfauthor={Yuanshuo Wang and Xiaolei Hou},pdftitle={Overthinking Contagion Collapse: Finite-Budget Thinking-Mode Distillation Failure and Zero-Teacher RL Recovery}}
\author{Yuanshuo Wang\textsuperscript{*} \qquad Xiaolei Hou\textsuperscript{*} \\
  \small\href{mailto:wangyuanshuo@mail.ustc.edu.cn}{\texttt{wangyuanshuo@mail.ustc.edu.cn}} \quad
  \small\href{mailto:houxiaolei@mail.ustc.edu.cn}{\texttt{houxiaolei@mail.ustc.edu.cn}} \\
  \small\textsuperscript{*}Equal contribution (co-first authors). \\[3pt]
  \small\url{https://github.com/Chosen-David/overthinking-contagion-collapse}}

\begin{document}
\maketitle

\begin{abstract}
On-policy distillation (OPD) from larger reasoning teachers is widely expected to strengthen small language models.
We audit short-horizon ($<12\%$ epoch), finite-budget ($1\text{k}$--$4\text{k}$ tokens), strict-\texttt{</think>} post-training on \texttt{Qwen3} (\texttt{0.6B}--\texttt{8B}) and diagnose \textbf{Overthinking Contagion Collapse} under token-level \textsc{Exact-RKL}.
Distilling a verbose \texttt{4B} thinking teacher into \texttt{0.6B} cuts MATH-500$@2048$ by $18$--$22$\,pp across Reverse-KL, Forward-KL, JSD, and closure-filtered OPD ($p_{\text{H}}{<}0.001$), pushing unclosed truncation from $55.0\%$ to $77.2\%$--$81.2\%$.
This failure is persistent.
It survives longer horizons, LR/KL damping, exact \texttt{float64} simplex \textsc{Stop-Shield}, official $T{=}0.6$ sampling, \textsc{Forced-}\texttt{</think>}, and \texttt{8B}$\to$\texttt{1.7B} transfer.
Fixed-prefix probing uncovers a $3.97$--$4.63\times$ pre-closing hesitation surge on closed Base prefixes, while a common-closed principal-stratum audit traces OOD IFEval losses primarily to truncation spillover.
Conversely, pure non-thinking answer-zone RKL avoids collapse, and zero-teacher length-aware RL cures truncation across scales.
Our minimal diagnostic reference \textbf{Budget-GRPO} lifts 3-seed MATH$@2048$ by $\stBudBaseMDelta$\,pp (\texttt{0.6B}) and $\stBudSevBaseMDelta$\,pp (\texttt{1.7B}) under our marginal joint gate (matching published RL baselines, though \textsc{Arora \& Zanette} Pareto-dominates both scales and conservative $df{=}2$ crossed-RE checks have limited power at $n{=}3$).
Its zero-verifier twin, \textbf{SelfSup-Budget-GRPO}, matches \textsc{Budget-GRPO} ($49.0\%$ vs.\ $49.2\%$) and preserves OOD IFEval without teacher rollouts or ground-truth labels.
\end{abstract}

% =============================================================================
\section{Introduction}

Thinking-mode models that delimit internal reasoning via \texttt{<think>...</think>} achieve strong mathematical accuracy \citep{deepseek2025r1,yang2025qwen3}.
Under tight post-training compute and inference token budgets, practitioners typically choose between on-policy distillation (OPD) from a larger teacher \citep{agarwal2024gkd,gu2024minillm,chen2026sropd,xu2026relayopd} and reinforcement learning (RL) on verifiable or self-consistent outcomes \citep{shao2024deepseekmath,liu2025drgrpo,arora2025efficient,zuo2025ttrl}.
\citet{li2026solving} recently showed that small \texttt{Qwen3} OPD students often solve problems yet fail to stop, whereas \textsc{OPSDC} \citep{sang2026opsdc} uses concise-prompted self-teachers to compress reasoning and \textsc{U-OPSD} \citep{li2026uopsd} applies unsupervised majority-vote self-distillation to boost reasoning accuracy.
We extend this line with a matched-compute causal audit isolating \emph{verbose-teacher overthinking transfer} under token-level OPD against symmetric zero-teacher length-aware RL and out-of-domain (OOD) instruction retention.

\begin{figure*}[t]
\centering
\includegraphics[width=\textwidth]{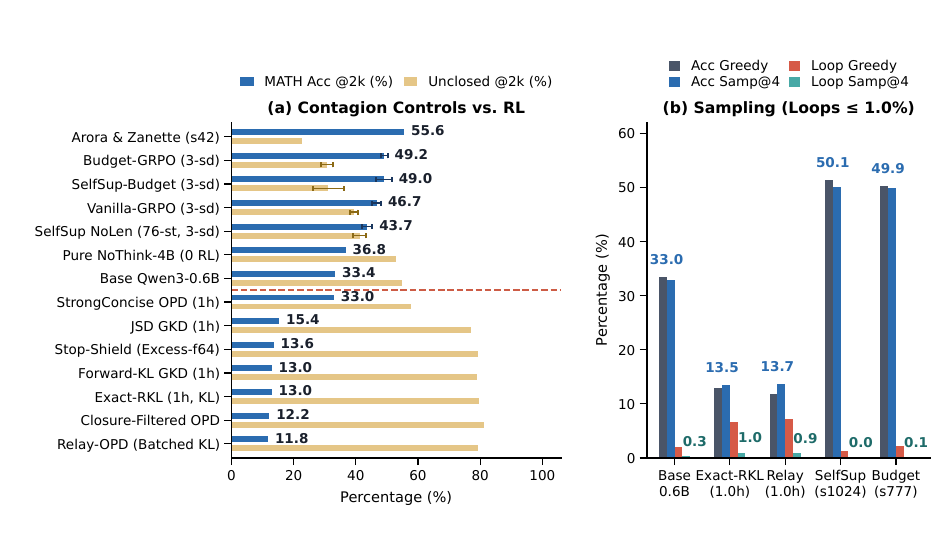}
\caption{\textbf{Finite-budget thinking-mode distillation collapses Qwen3-0.6B across duration, horizon, divergence, and shielding controls, while zero-teacher RL reverses truncation.}
\textbf{(a)} Controls on Qwen3-0.6B without instruction gating: the red dashed line separates arms below Base ($33.4\%$ MATH-500$@2048$, all thinking-teacher OPD runs) from arms above Base (pure non-thinking 4B RKL and all zero-teacher RL runs; $\pm 1$\,SD error bars for 3-seed arms only).
\textbf{(b)} Official Qwen3 sampling ($T{=}0.6$, $\text{top\_p}{=}0.95$, $\text{top\_k}{=}20$, Avg@4) cuts tail loops to $\le \mSampLoopMax\%$ while leaving thinking-mode OPD collapsed.}
\label{fig:hero}
\end{figure*}

Under strict \texttt{</think>} closure and matched $1.00$\,Acc$\cdot$h budgets, we observe \textbf{Overthinking Contagion Collapse} (Figure~\ref{fig:hero}): on a convex quadrilateral in MATH-500 (gold $120^\circ$; Appendix~\ref{app:traces}), Base Qwen3-0.6B closes in $933$ tokens, whereas \textsc{Exact-RKL} OPD from Qwen3-4B derives $120^\circ$ yet spirals into doubts until truncating unclosed at $2048$ tokens for zero credit.

Within this short-horizon \texttt{Qwen3} token-level OPD regime, collapse is not transient.
Section~\ref{sec:contagion} rules out short duration, rollout truncation, LR/KL damping, divergence choice (Reverse-KL, Forward-KL, JSD), closure filtering, exact simplex stop shielding, and batched KL handoffs.
Even \textsc{Forced-}\texttt{</think>} \citep{muennighoff2025s1} on collapsed OPD trails Base \textsc{Forced-}\texttt{</think>} by $7.8$--$10.2$\,pp.
Collapse replicates on \texttt{8B}$\to$\texttt{1.7B} ($\stEightMDelta$\,pp), whereas pure non-thinking 4B answer-zone RKL avoids collapse ($36.8\%$), and a common-closed principal-stratum audit ($C_{\text{base}}\!\cap\!C_{\text{OPD}}$) traces OOD IFEval drops primarily to \emph{truncation spillover} ($p_{\text{M}}\ge 0.064$).

Discarding the verbose thinking teacher cures truncation across scales (Sections~\ref{sec:method}--\ref{sec:ablations}).
We present an empirical diagnostic and benchmark study of short-horizon, finite-budget \texttt{Qwen3} post-training, comparing published efficient-reasoning RL baselines \citep{liu2025drgrpo,arora2025efficient,hou2025thinkprune} and inference controls symmetrically at \texttt{0.6B} and \texttt{1.7B} alongside \textbf{Budget-GRPO} and label-free \textbf{SelfSup-Budget-GRPO}.
Our four contributions are:
\begin{enumerate}[leftmargin=*,itemsep=0pt,topsep=1pt]
    \item \textbf{Causal Contagion Audit.} We isolate short-horizon thinking-OPD collapse across duration, horizon, damping, divergences, filtering, simplex shielding, forced closing, teacher compression, sampling, and pre-closing hesitation.
    \item \textbf{Symmetric Multi-Scale Benchmark.} We audit \texttt{0.6B}, \texttt{1.7B}, and \texttt{4B} across six suites and three seeds against RL and inference baselines.
    \item \textbf{Step-Matched Zero-Verifier RL.} We evaluate offline \textsc{SelfSup-Budget-GRPO} at 76-step parity against 3-seed no-length TTRL and supervised \textsc{Budget-GRPO}.
    \item \textbf{OOD Spillover \& Two-Tier Audit.} We pair common-closed IFEval/IFBench audits with joint item-Holm, unpaired seed-Welch, and crossed-RE checks.
\end{enumerate}

% =============================================================================
\section{Experimental Protocol \& Audit Hygiene}

\paragraph{Strict \texttt{</think>} Closure \& Decoding.}
All native thinking runs use Qwen3's chat template (\texttt{enable\_thinking=True}); a trace is \emph{closed} iff \texttt{<think>} terminates with \texttt{</think>} within budget $B$ (only post-\texttt{</think>} text is graded; unclosed outputs score zero).
We report strict accuracy, \textbf{Uncl} (unclosed $@2048$), \textbf{CAcc} ($\mathrm{Acc}/(1{-}\mathrm{Uncl})$), and \textbf{Loop} ($@4096$ repeating its trailing $24$/$48$/$80$-char suffix $\ge 3\times$ in the final $400$ chars).
Main runs use greedy decoding to $B_{\max}{=}4096$ with nested truncation at $B{\in}\{1024, 2048, 4096\}$, paired with official sampling ($T{=}0.6$, $\text{top\_p}{=}0.95$, $\text{top\_k}{=}20$, Avg@4; Table~\ref{tab:sampling}).
Occasional $1\text{k}{>}2\text{k}$ inversions ($0.36$--$2.5$\,pp) arise when post-\texttt{</think>} text revises an answer; frozen Base 0.6B exhibits $2.0$\,pp MATH / $1.5$\,pp IFEval \texttt{bf16} drift between 2k-cap and 4k-cap harnesses (Table~\ref{tab:ablations}'s $0.5$\,h probes are compared within-batch).

\paragraph{Benchmarks, Decontamination \& Grading.}
We evaluate $2{,}972$ test items across GSM8K ($1{,}319$; \citealp{cobbe2021gsm8k}), MATH-500 ($500$; \citealp{hendrycks2021math,lightman2024verify}), MinervaMath ($272$; \citealp{lewkowycz2022minerva}), AMC23 ($40$; \citealp{maa2023amc23}), IFEval ($541$; \citealp{zhou2023ifeval}), and IFBench ($300$ OOD; \citealp{pyatkin2025ifbench}).
Training uses $14{,}659$ GSM8K$+$MATH prompts; body-only decontamination confirms $0/2{,}972$ exact matches ($0.00\%$ 13-gram overlap on Minerva/IFEval/IFBench; Appendix~\ref{app:hyper}), with $97.8\%$--$100.0\%$ SymPy agreement.

\paragraph{Pre-Registration, Compute \& Joint Two-Tier Statistics.}
Seed \texttt{42} served for development; \textsc{Minerva-272}, \textsc{AMC23-40}, and seeds \texttt{\{777,1024,3407\}} remained held out until freeze.
Main arms run $1.00$\,Acc$\cdot$h in \texttt{bf16} on one accelerator (Appendix~\ref{app:cost}; disclosing a $1.57\times$ 0.6B RL slowdown from a \texttt{chunk\_size=48$\to$32} regression in Table~\ref{tab:ablations}: $74$--$82$ vs.\ $48$--$50$ steps/h).
Our \textbf{joint two-tier gate} combines (i) \textbf{item-level} $100\text{k}$-draw paired percentile bootstrap CIs, sign-flip permutation ($+1$, $p_{\text{P}}$) or log-space exact McNemar ($p_{\text{M}}$), and per-family Holm FWER ($p_{\text{H}}$), with (ii) \textbf{seed-level} unpaired Welch $t$-tests ($p_{\text{W}}$, $df_{\text{W}}$; $df_{\text{W}}{=}2$ vs.\ base) and seed Holm ($p_{\text{W,H}}$).
Multi-seed claims require both tiers $<0.05$; Tables~\ref{tab:bootstrap_math}--\ref{tab:bootstrap_ood} add non-negative clamped crossed-RE checks ($V_{\mathrm{tot,NN}} = \max(V_{\mathrm{item}}, V_{\mathrm{seed}}, V_{\mathrm{item}}{+}V_{\mathrm{seed}}{-}V_{\mathrm{int}})$, 26/42 clamped, not exact REML; $df{=}2$ and bounded independent-MS $df_{\mathrm{WS}}$).
OOD NI tests $H_0{:}\;\Delta{\le}{-}3.0$\,pp via percentile bootstrap ($90\%$ CIs; ${-}1.8$\,pp IFBench).

% =============================================================================
\section{Overthinking Contagion Collapse}
\label{sec:contagion}

\subsection{Causal Controls Across Horizon, Duration, Shielding, and Scale}
All OPD controls below use token-level \textsc{Exact-RKL} (leaving \texttt{pg\_rkl} and multi-epoch $8\text{k}$--$16\text{k}$ horizons open).
Beyond our initial $1.00$\,Acc$\cdot$h baselines (\textsc{Exact-RKL}, \citealp{gu2024minillm,agarwal2024gkd}; adapted \textsc{SR-OPD}, \citealp{chen2026sropd}; \textsc{Concise-4B OPD}; \textsc{Budget-Shaped OPD}; and \textsc{Concise-4B SFT} on $573$ verified traces, $97.4\%$ prep; Appendix~\ref{app:hyper}), we evaluate controls at matched optimizer settings ($\beta_{\mathrm{KL}}{=}0.03$, $T{=}0.8$, RL-matched LR; Tables~\ref{tab:main} and~\ref{tab:main_full}, Figure~\ref{fig:hero}(a)):
\begin{itemize}[leftmargin=*,itemsep=0pt,topsep=1pt]
    \item \textbf{Duration ($2.0$\,h), Horizon ($L_{\max}{=}2560$) \& LR/KL Damping.} Extending \textsc{Exact-RKL} to $2.0$\,h ($+1$\,h, $\text{LR}{=}6{\times}10^{-6}$) fails to recover ($13.0\%{\to}12.4\%$ MATH$@2\text{k}$, $79.0\%$ unclosed, $p_{\text{H}}\stExactTwoMPholm$). Raising $L_{\max}{=}2560$ worsens collapse ($11.4\%$, $80.8\%$ unclosed). Lowering LR $4\times$ ($2{\times}10^{-6}$) with $3.3\times$ stronger KL ($\beta_{\mathrm{KL}}{=}0.10$, $0.5$\,h) still drops to $\mLrKlAcc\%$ ($\stLrKlMDelta$\,pp, $p_{\text{H}}\stLrKlMPholm$, $\mLrKlAccUncl\%$ unclosed).
    \item \textbf{Divergence, Filtering \& Simplex \textsc{Stop-Shield}.} GKD Forward-KL ($\mFklAcc\%$, $\mFklAccUncl\%$ unclosed), JSD ($\mJsdAcc\%$, $\mJsdAccUncl\%$), and \textsc{Closure-Filtered OPD} on closed rollouts only ($\mClFiltAcc\%$, $\mClFiltAccUncl\%$) all collapse ($p_{\text{H}}{<}0.001$). Raw-logit clamping $\max(z_T, z_S{+}0.5)$ lacked shift invariance ($\Delta\mathrm{LSE}{=}{+}8.81{\pm}3.91$), yet exact \texttt{float64} excess-only simplex \textsc{Stop-Shield} over $S{=}\{\texttt{</think>},\texttt{EOS}\}$ (Appendix~\ref{app:proofs}) still collapses ($\mStopShAcc\%$, $\mStopShAccUncl\%$), as does adapted batched-KL \textsc{Relay-OPD} ($11.8\%$, $p_{\text{H}}\stRelayMPholm$). \textsc{Forced-}\texttt{</think>} on collapsed \textsc{Exact-RKL} ($\mFcExactM\%$) and \textsc{Relay-OPD} ($\mFcRelayM\%$) still trails Base \textsc{Forced-}\texttt{</think>} ($46.8\%$) by $7.8$--$10.2$\,pp.
    \item \textbf{Pure Non-Thinking Counterfactual.} \textsc{NoThink-4B} Exact-RKL on post-\texttt{</think>} answer tokens only (zero RL) avoids collapse ($36.8\%$ MATH$@2\text{k}$, $+3.4$\,pp, $p_{\text{H}}\stPureNtMPholm$; $53.0\%$ unclosed, $78.3\%$ \textbf{CAcc}). Contrasting \textsc{Pure NoThink-4B} ($121\text{k}$ gradient-update / $162\text{k}$ teacher-prefill tokens) against \textsc{Closure-Filtered OPD} ($269\text{k}$ update / $286\text{k}$ prefill tokens inside closed \texttt{<think>}, $12.2\%$) separates thinking-zone supervision from volume (while confounding teacher mode with post-\texttt{</think>} masking; Limitations).
    \item \textbf{Teacher Compression Dose-Response.} Compressing Qwen3-4B ($0{\to}1{\to}2$\,h; Tables~\ref{tab:hyper}, \ref{tab:main_full}) lowers teacher unclosed rate ($64.2\%{\to}50.8\%{\to}40.2\%$) and lifts accuracy ($21.2\%{\to}31.6\%{\to}45.2\%$, above Base 0.6B's $33.4\%$). Student $1$\,h OPD recovers monotonically ($13.0\%{\to}21.6\%{\to}33.0\%$), confirming teacher verbosity drives collapse; yet after $3.0$\,Acc$\cdot$h total, \textsc{StrongConcise-4B OPD} (teacher $40.2\%$, student $57.6\%$ unclosed) still trails Base on MATH (${-}0.4$\,pp) and drops IFEval by $\stStrOpdIDelta$\,pp ($p_{\text{P}}\stStrOpdIPperm$, $p_{\text{H}}\stStrOpdIPholm$, $p_{\text{NI}}\stStrOpdIPni$).
    \item \textbf{Cross-Scale (\texttt{8B}$\to$\texttt{1.7B}) \& \texttt{Qwen2.5} Control.} Base thinking unclosed rates remain high across all four scales ($55.0\%$ 0.6B, $70.0\%$ 1.7B, $64.2\%$ 4B, $\mBaseEightAccUncl\%$ 8B at $\mBaseEightAcc\%$ MATH$@2\text{k}$; non-monotonic between 1.7B and 4B). \texttt{Qwen3-8B}$\to$\texttt{1.7B} ($1.0$\,h \textsc{Exact-RKL}) replicates collapse ($12.6\%$ vs.\ $18.2\%$ Base, $\stEightMDelta$\,pp, $p_{\text{H}}\stEightMPholm$; GSM8K ${-}8.2$\,pp; $77.8\%$ unclosed), while \texttt{4B}$\to$\texttt{1.7B} slips mildly ($16.8\%$--$17.0\%$). Non-thinking \texttt{Qwen2.5-7B}$\to$prompted-\texttt{<think>} \texttt{1.5B} ($0.5$\,h; Table~\ref{tab:crossgen}) acts as a negative control: OPD \emph{shortens} MATH traces ($548.5{\to}519.4$ tok $@4\text{k}$) with budget-flat unclosed rates ($41.4/41.2/41.2\%$; $\stQtfOpdMDelta$\,pp, $p_{\text{H}}\stQtfOpdMPholm$) via format-tag dropping, while \textsc{Budget-GRPO} hits $40.4\%$ ($\stQtfBudMDelta$\,pp, $p_{\text{H}}\stQtfBudMPholm$, $0.6\%$ unclosed).
\end{itemize}

\TableSamplingCheck

\begin{figure*}[t]
\centering
\includegraphics[width=\textwidth]{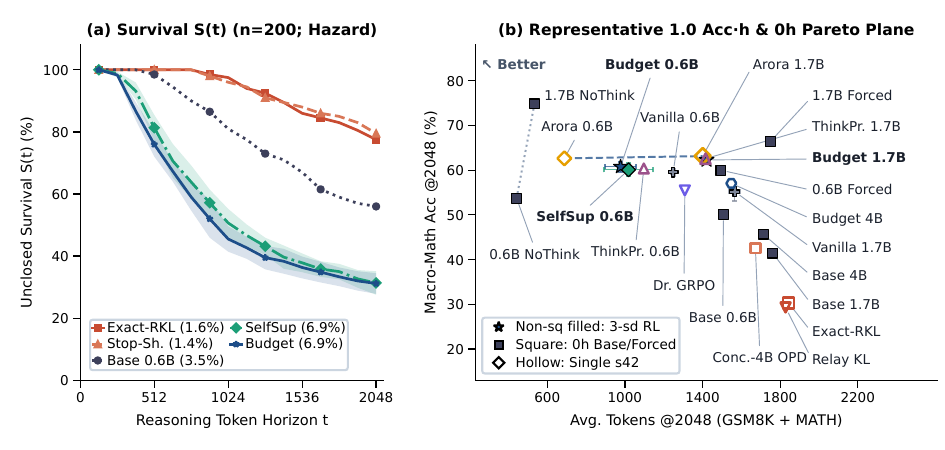}
\caption{\textbf{Thinking-OPD halves closure hazard while zero-teacher RL shifts the accuracy--token plane upward.}
\textbf{(a)} Direct empirical survival $S_\pi(t)$ over $200$ MATH-500 prompts (legend lists arithmetic-mean 16-bin hazards $\widehat{h}_{\text{bin}}$; shaded $\pm 1$\,SD bands for 3-seed \textsc{SelfSup} and \textsc{Budget-GRPO}; stochastic $T{=}0.6$ curves mirror greedy).
\textbf{(b)} Representative 21-arm equal-$1.00$\,Acc$\cdot$h \& $0$\,h inference Pareto plane (GSM8K$+$MATH-500 avg.\ tokens vs.\ macro-accuracy $@2048$, with $\pm 1$\,SD crosses for 3-seed RL, dual frontiers for $0$\,h inference [dotted] vs.\ $1.0$\,h thinking [dashed], and all $0$\,h \textsc{NoThink}/\textsc{Forced-}\texttt{</think>} baselines).}
\label{fig:hazard}
\end{figure*}

\subsection{Stochastic Sampling Verification}
\label{sec:sampling}
Table~\ref{tab:sampling} evaluates matched checkpoints under official Qwen3 stochastic sampling ($T{=}0.6$, $\text{top\_p}{=}0.95$, $\text{top\_k}{=}20$, Avg@4).
Sampling cuts greedy 0.6B OPD tail loops ($\mGreedyLoopMin\%$--$\mGreedyLoopMax\%$) to $\le \mSampLoopMax\%$, yet $0.5$\,h/$1.0$\,h \textsc{Exact-RKL} ($10.3\%/13.5\%$) and canonical batched-KL \textsc{Relay-OPD} ($13.7\%$ MATH, $45.8\%$ GSM8K, $78.8\%$ unclosed) stay collapsed ($p_{\text{H}}{<}0.001$).
Zero-teacher RL keeps its full edge on full MATH-500 Avg@4: \textsc{Budget-GRPO} s777 ($49.9\%$), \textsc{SelfSup} s1024 ($50.1\%$), and \textsc{Vanilla-GRPO} s777 ($45.7\%$; all $p_{\text{H}}{<}0.001$, $\le 0.1\%$ loops) strongly beat Base ($33.0\%$), mirroring GSM8K-1319 Avg@4 ($73.5\%/71.6\%/73.4\%$ vs.\ $66.7\%$).

\subsection{Discrete Survival Diagnostic Identity}
For a stochastic autoregressive policy $\pi$ and fixed prompt $x$, define strict closure time $T = \inf\{t \ge 1 : y_t = \texttt{</think>} \land \texttt{<think>}\in y_{<t} \land \texttt{EOS}\notin y_{<t}\}$ (single-token \texttt{</think>} on \texttt{Qwen3}; entering an absorbing non-closure state $T{=}\infty$ upon \texttt{EOS} before \texttt{</think>}), conditional step hazard $h_\pi(t \mid x, y_{<t}) = \pi(\texttt{</think>} \mid x, y_{<t})\,\mathbb{I}[\texttt{<think>}\in y_{<t} \land \texttt{EOS}\notin y_{<t}]$, and prompt-level hazard $\bar{h}_\pi(t \mid x) = \Pr_\pi(T{=}t \mid T{\ge}t, x)$.

\begin{observation}[Survival \& Covariate-Shift Identity]
\label{prop:contagion}
For any stochastic policy $\pi$, fixed prompt $x$, and budget $B \ge 1$ with $S_\pi(t{-}1 \mid x) > 0$ and $\bar{h}_\pi(t \mid x) < 1$ for $t \le B$, $S_\pi(B \mid x) = \Pr_\pi(T > B \mid x) = \prod_{t=1}^{B}(1 - \bar{h}_\pi(t \mid x))$.
Defining dataset-marginal survival $S_\pi(B) = \mathbb{E}_x[S_\pi(B \mid x)]$ and conditional closed accuracy $\mathrm{CAcc}_\pi(B) = \Pr_\pi(\text{correct} \mid T \le B)$, strict closure yields $\mathrm{Acc}_\pi(B) = (1 - S_\pi(B))\,\mathrm{CAcc}_\pi(B) \le 1 - S_\pi(B)$ when $S_\pi(B) < 1$.
Conditioned on $(x, t)$, the hazard shift decomposes identically as
\begin{equation}
\label{eq:covshift}
\begin{aligned}
&\bar{h}_{\pi_S}(t{\mid}x) - \bar{h}_{\pi_0}(t{\mid}x) \\
&\;= \mathbb{E}_{p_{\pi_0}(\cdot \mid x, T\ge t)}\!\big[h_{\pi_S}(t{\mid}x,y_{<t}) - h_{\pi_0}(t{\mid}x,y_{<t})\big] \\
&\quad + \sum_{y_{<t}} \Delta p_t(y_{<t}{\mid}x)\, h_{\pi_S}(t{\mid}x, y_{<t}),
\end{aligned}
\end{equation}
where $\Delta p_t(y_{<t}\mid x) = p_{\pi_S}(y_{<t}\mid x, T{\ge}t) - p_{\pi_0}(y_{<t}\mid x, T{\ge}t)$.
\end{observation}

Derivation appears in Appendix~\ref{app:proofs}.
Figure~\ref{fig:hazard}(a) measures 200-item survival $S_\pi(t)$ and 16-bin hazards $\widehat{h}_{\text{bin}}$ (greedy/$T{=}0.6$): \textsc{Exact-RKL} ($1.6\%/1.3\%$) and \texttt{float64} \textsc{Stop-Shield} ($1.4\%/1.4\%$) halve Base ($3.5\%/3.3\%$), whereas 3-seed \textsc{SelfSup} ($6.9\%/6.6\%$) and \textsc{Budget-GRPO} ($6.9\%/6.8\%$) double it.
Auditing Eq.~\eqref{eq:covshift} descriptively under raw $T{=}1.0$ softmax on greedy/$T{=}0.6$ rollouts ($n{=}200$; off-policy w.r.t.\ Eq.~\eqref{eq:covshift} and exposure-pooled, e.g., $0.000265$ vs.\ $0.000441$ per-item mean; Appendix~\ref{app:proofs}) shows sharp closing boundaries ($h_\pi{\in}[0.9996, 1.0000]$ vs.\ ${\approx}10^{-8}$; $99.3\%$--$100.3\%$ occupancy share), expected at any sparse boundary.
Our non-tautological causal test probes reflection tokens (\emph{Wait/Alternatively/However/Actually/Hmm/...}) across $200$ fixed Base $32$-token pre-closing windows (Table~\ref{tab:reflection_probe}).
On strictly closed Base prefixes ($n{=}88$), \textsc{Exact-RKL} ($1.68\%$, $4.63\times$), \textsc{Forward-KL} ($1.44\%$, $3.97\times$), and \texttt{float64} \textsc{Stop-Shield} ($1.60\%$, $4.43\times$) quadruple Base hesitation ($0.36\%$), whereas 3-seed \textsc{Budget-GRPO} ($0.07\%$) and \textsc{SelfSup} ($0.08\%$) suppress it.
Across all $200$ windows ($n{=}88$ closed $+$ $112$ truncated), OPD doubles Base ($1.10\%$--$1.22\%$ vs.\ $0.58\%$, $1.89$--$2.10\times$, $p{=}0.0001$; cues $16.4{\to}20.6$--$23.6$), \textsc{StrongConcise-4B OPD} attenuates it ($0.67\%$), \texttt{8B}$\to$\texttt{1.7B} raises it ($0.77\%{\to}0.84\%$), and 3-seed RL cuts it to $0.40\%$--$0.41\%$ ($p{=}0.0001$).

% =============================================================================
\section{Zero-Teacher Cure: Budget-GRPO \& SelfSup}
\label{sec:method}

\subsection{Minimal Budget-GRPO Reference Formulation}
To eliminate teacher verbosity drift, we optimize native student trajectories via zero-teacher length-aware RL: for each prompt $x$, we sample $K$ rollouts $\{y_1, \dots, y_K\} \sim \pi_{\theta_{\mathrm{old}}}(\cdot \mid x)$ ($T{=}0.8$, $\text{top\_p}{=}0.95$) up to $L_{\max}{=}1536$ ($K{=}6$ on 0.6B; $K{=}4$ on 1.7B/4B).
Let $c_i \in \{0,1\}$ denote strict closure, $L_i = L_{\mathrm{think}}(y_i)$ thinking length, and $v_i \in \{0,1\}$ symbolic correctness.
With $\phi(L) = \mathrm{clip}\big(\frac{L_{\max}-\max(L, L_{\min})}{L_{\max}-L_{\min}}, 0, 1\big)$ ($\alpha{>}0, L_{\max}{>}L_{\min}$):
\begin{equation}
\label{eq:reward}
r(y_i) =
\begin{cases}
1 + \alpha\,\phi(L_i), & c_i{=}1,\, v_i{=}1 \\
0, & c_i{=}1,\, v_i{=}0 \\
-\gamma, & c_i{=}0
\end{cases}
\end{equation}
with defaults $\alpha{=}0.55$, $\gamma{=}0.40$, and $L_{\min}{=}128$.
Advantages are $A_i = \mathrm{clip}(z_i, {-}2, 2)$ with $z_i = (r_i - \bar{r})/(\sigma_r + 10^{-6})$ (\texttt{ddof=0}, $\sigma_r > 10^{-5}$); all-unclosed groups assign $A_{\mathrm{dead}}{=}{-}0.45$ to the first rollout (two in \textsc{SelfSup}).
We minimize unclipped 1-step REINFORCE + $k_3$ KL against frozen $\pi_0$:
\begin{equation}
\label{eq:grpo}
\begin{aligned}
\mathcal{L}(\theta) &= \frac{1}{|\mathcal{B}|}\sum_{(x,y_i)\in\mathcal{B}} \frac{1}{|y_i|}\sum_{t=1}^{|y_i|} \Big[
  \beta_{\mathrm{KL}}\,\widehat{d}_{\mathrm{KL}}(y_{i,t}) \\
  &\qquad\qquad - A_i \log \pi_\theta(y_{i,t}\!\mid\! y_{i,<t},x) \Big],
\end{aligned}
\end{equation}
with $\beta_{\mathrm{KL}}{=}0.03$ and $\widehat{d}_{\mathrm{KL}} = e^{\Delta} - \Delta - 1$, $\Delta = \mathrm{clip}(\log \pi_0 - \log \pi_\theta, {-}10, 10)$.

\TableMainScoreboardCore

\begin{remark}[Reward Floor \& Gradient Caveat]
\label{rem:floor}
Under Eq.~\eqref{eq:reward} ($\alpha{>}0, L_{\max}{>}L_{\min}, \sigma_r{>}10^{-5}$, \texttt{ddof=0}):
(1) for closed correct traces with $L_{\min}{\le}L_1{<}L_2{\le}L_{\max}$, $A_1{>}A_2$ holds unconditionally for $2{\le}K{\le}9$ ($|z_i|{<}1{<}2$ at $K{=}2$; Samuelson $|z_i|{\le}\sqrt{3}{<}2$ at $K{=}4$; Cauchy--Schwarz $|z_{(2)}|{\le}\sqrt{(K{-}2)/2}{<}2$ for $3{\le}K{\le}9$; Appendix~\ref{app:proofs});
(2) for $L_1,L_2{\le}L_{\min}$, $A_1{\equiv}A_2$, though Eq.~\eqref{eq:grpo}'s $1/|y_i|$ normalization breaks strict gradient-level length invariance.
\end{remark}

\subsection{Offline Zero-Verifier SelfSup Twin}
\textbf{SelfSup-Budget-GRPO} replaces verifier labels with in-group modal answers from closed rollouts (requiring modal count $\ge 2$; skipping unrepeated groups; applying $A_{\mathrm{dead}}{=}{-}0.45$ to all-unclosed groups).
Unlike online test-time RL \citep{zuo2025ttrl} and parallel to offline entropy minimization \citep{zhang2025empo}, it trains once offline and generalizes zero-shot.

% =============================================================================
\section{Main Experimental Results}

\begin{figure*}[t]
\centering
\includegraphics[width=\textwidth]{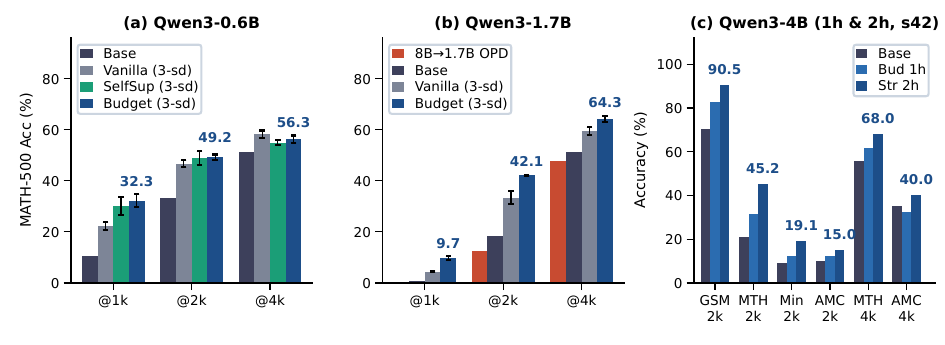}
\caption{\textbf{Zero-teacher length-aware RL cures truncation across 0.6B, 1.7B, and 4B.}
Symmetric 3-seed confirmation error bars ($\pm 1$\,SD) on \textbf{(a)} 0.6B and \textbf{(b)} 1.7B, plus \textbf{(c)} key $@2\text{k}/@4\text{k}$ slices for 4B self-compression ($1$\,h Budget-GRPO and $2$\,h StrongConcise-4B, seed 42).}
\label{fig:scales}
\end{figure*}

Table~\ref{tab:main} (full 40+-arm scoreboard: Table~\ref{tab:main_full}) and Figure~\ref{fig:scales} summarize tri-budget results across 0.6B--4B (two-tier inference and per-seed tables: Appendix~\ref{app:ci}).

\paragraph{1. Zero-Teacher RL Cures Contagion on Qwen3-0.6B.}
Every zero-teacher RL arm reverses collapse at $1.00$\,Acc$\cdot$h (Figure~\ref{fig:hazard}(b)).
Across confirmation seeds \texttt{\{777,1024,3407\}}, \textsc{Budget-GRPO} lifts MATH$@1\text{k}/2\text{k}$ by $+21.9/\stBudBaseMDelta$\,pp ($49.2{\pm}1.1\%$; $p_{\text{H}}\stBudBaseMPholm$, $p_{\text{W}}\stBudBaseMPw$, $p_{\text{W,H}}\stBudBaseMPwH$), GSM8K$@1\text{k}$ by $+23.3$\,pp ($69.6\%$), Minerva$@2\text{k}$ by $+5.3$\,pp ($13.7\%$), and AMC23$@2\text{k}$ by $\stBudBaseADelta$\,pp ($29.2\%$; $p_{\text{P}}\stBudBaseAPperm$, $p_{\text{H}}\stBudBaseAPholm$, $p_{\text{W}}\stBudBaseAPw$), cutting 4-math $@2\text{k}$ tokens by $26.0\%$ ($35.1\%$ GSM8K$+$MATH).

\paragraph{2. Symmetric Baselines Across 0.6B and 1.7B.}
At \texttt{0.6B} ($1.00$\,Acc$\cdot$h, s42), \textsc{Dr.\ GRPO} ($40.8\%$) cures mildly, \textsc{ThinkPrune} ($48.2\%$) matches \textsc{Budget-GRPO} ($p_{\text{H}}\stTpBudMPholm$), and \citet{arora2025efficient} ($\lambda_{\text{len}}{=}0.4$) leads MATH ($55.6\%$, $\stAroraBudMDelta$\,pp, $p_{\text{H}}\stAroraBudMPholm$), Pareto-dominating \textsc{Budget-GRPO} at \emph{both} 0.6B ($688$ vs.\ $978$ tok) and 1.7B ($1401$ vs.\ $1421$ tok; $43.2\%$ vs.\ $42.1\%$, alongside \textsc{ThinkPrune} $42.8\%$; $p_{\text{H}}\stAroraSevMPholm$, $p_{\text{H}}\stTpSevMPholm$; Figure~\ref{fig:hazard}(b)).
Zero-training controls compete strongly $@2\text{k}$: \textsc{Forced-}\texttt{</think>} beats \textsc{Budget-GRPO} on 4/6 (0.6B) and 5/6 suites (1.7B; $52.0\%$ vs.\ $42.1\%$ MATH), and \textsc{Base 1.7B NoThink} leads MATH$@2\text{k}/4\text{k}$ ($67.8\%/68.8\%$).
Zero-teacher RL instead offers native closing without external hooks, beating \textsc{NoThink} $@4\text{k}$ on 5/6 1.7B suites (GSM8K $88.1/81.9$, Minerva $23.7/19.1$, AMC23 $42.5/35.0$, IFEval $69.1/66.5$, IFBench $19.3/17.7\%$; cf.\ \citealp{zhang2025adaptthink}).

\paragraph{3. Scale-Dependent Trade-Off vs.\ 3-Seed \textsc{Vanilla-GRPO}.}
On 0.6B, \textsc{Budget-GRPO} beats \textsc{Vanilla-GRPO} $@1\text{k}$ ($+6.4$\,pp GSM8K, $+10.0$\,pp MATH), while $@2\text{k}$ MATH ($\stBudVanMDelta$\,pp; $p_{\text{H}}\stBudVanMPholm$, $p_{\text{W}}\stBudVanMPw$) and AMC23 ($\stBudVanADelta$\,pp; $p_{\text{H}}\stBudVanAPholm$, $p_{\text{W}}\stBudVanAPw$) miss our joint gate, trading $6.1$\,pp \textbf{CAcc} ($71.0\%$ vs.\ $77.1\%$) and trailing $@4\text{k}$ ($56.3\%$ vs.\ $58.3\%$).
At 1.7B, \textsc{Budget-GRPO} beats \textsc{Vanilla-GRPO} at all budgets ($\stBudSevVanMDelta$\,pp MATH$@2\text{k}$, $+4.8$\,pp $@4\text{k}$; \textbf{CAcc} $73.3\%$ vs.\ $71.5\%$) as Base 1.7B's $70.0\%$ truncation caused skipped groups ($80.8\%$ on s3407); MATH$@2\text{k}$ clears item Holm ($p_{\text{H}}\stBudSevVanMPholm$) and bounded Satterthwaite crossed-RE ($p_{\mathrm{WS,H}}{=}0.047$) while seed-borderline at $n{=}3$ ($p_{\text{W}}\stBudSevVanMPw$, $p_{\text{W,H}}\stBudSevVanMPwH$).

\paragraph{4. Step-Matched \textsc{SelfSup} \& 4B Compression.}
Zero-teacher, label-free 3-seed \textsc{SelfSup-Budget-GRPO} matches \textsc{Budget-GRPO} on 0.6B MATH$@2\text{k}$ ($49.0\%$ vs.\ $49.2\%$, $p_{\text{H}}\stSelfBudMPholm$, $p_{\text{W}}\stSelfBudMPw$) and Minerva ($14.1\%$).
Step-76 3-seed \textsc{SelfSup NoLen TTRL} ($\mNoLenThreeAcc{\pm}\mNoLenThreeStd\%$, \texttt{chunk\_size=32}; vs.\ $37.8\%$ at 50 steps, Table~\ref{tab:seeds}) halves the earlier gap: \textsc{SelfSup} keeps $\stSelfNoLenMDelta$\,pp item-level ($p_{\text{H}}\stSelfNoLenMPholm$) but is seed-borderline ($p_{\text{W}}\stSelfNoLenMPw$, $df_{\text{W}}{=}\stSelfNoLenMDfW$, $p_{\text{W,H}}\stSelfNoLenMPwH$; matched s777 $+6.0$\,pp, $p_{\text{H}}{=}0.074$; IFEval NI joint $p_{\text{NI,H}}\stSelfNoLenIPniH$, $p_{\text{W,NI,H}}\stSelfNoLenIPwNIH$), plus $+7.2$\,pp on 1.7B.
Qwen3-4B self-compresses strongly: $1.01$\,h lifts MATH$@2\text{k}$ by $\stFourBudMDelta$\,pp ($31.6\%$), and $2.0$\,h (\textsc{StrongConcise-4B}) hits $45.2\%$ MATH$@2\text{k}$ ($\stFourStrMDelta$\,pp, $p_{\text{H}}\stFourStrMPholm$), $90.5\%$ GSM8K, $68.0\%$ MATH$@4\text{k}$, and $79.7\%$ IFEval ($+2.4$\,pp, $p_{\text{NI,H}}\stFourStrIPniH$, $p_{\text{P}}\stFourStrIPperm$).

% =============================================================================
\section{Ablations \& OOD Truncation Spillover}
\label{sec:ablations}

\begin{figure*}[t]
\centering
\includegraphics[width=\textwidth]{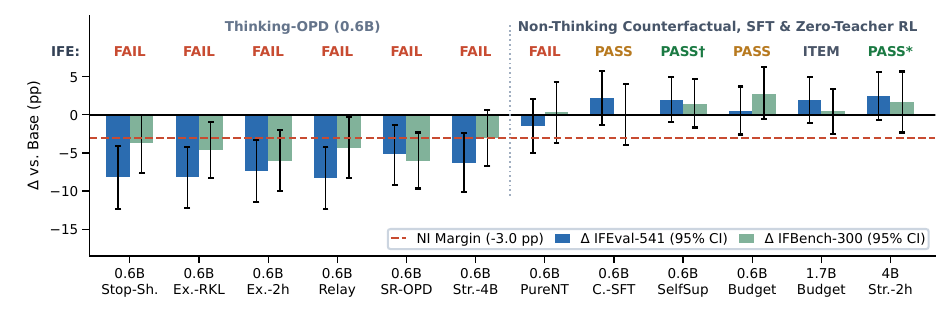}
\caption{\textbf{Zero-teacher RL preserves OOD instruction following where every 0.6B thinking-OPD variant fails.}
Paired $95\%$ CIs vs.\ Base $@2048$ on IFEval-541 (blue) and IFBench-300 (sage); dashed: ${-}3.0$\,pp NI margin. \textbf{IFEval} badges: \textbf{PASS$^\dagger$} (joint $<0.05$; crossed-RE $df{=}2$ $p_{\text{H}}\mSelfCrePniH$, $df_{\mathrm{WS}}$ $.005$), \textbf{PASS*} (single-seed Holm), \textbf{ITEM} (item Holm only; seed $.073$), \textbf{PASS} (unadj.), \textbf{FAIL}.}
\label{fig:ood}
\end{figure*}

\TableOODSpillover

\paragraph{Common-Closed Principal-Stratum OOD Spillover Audit.}
Because marginal \textbf{CAcc} suffers selection bias when OPD closes fewer prompts ($73.9\%$--$89.1\%$ vs.\ $93.2\%$ Base), Table~\ref{tab:ood_spillover} decomposes $C_{\text{base}}\!\cap\!C_{\text{cand}}$ via $\Delta_{\text{tot}}{=}\frac{|C_{\cap}|}{N}\Delta_{\cap}{+}\Delta_{\text{tr}}{+}\Delta_{\text{new}}$.
Across all $18$ audited thinking-OPD arms ($10$ in Table~\ref{tab:ood_spillover}; $14$ at 0.6B, $4$ at 1.7B), IFEval $\Delta_{\cap}$ is non-significant ($p_{\text{M}}\ge 0.064$), while newly truncated items drive drops at 0.6B ($\Delta_{\text{tr}}{=}{-}3.5$ to ${-}11.1$\,pp; $@4\text{k}$ unclosed $8.9\%$--$22.9\%$ vs.\ $6.3\%$ Base) and mildly at 1.7B ($\Delta_{\text{tr}}{=}{-}2.4$ to ${-}3.9$\,pp; $@4\text{k}$ $6.8\%$--$8.3\%$).
On IFBench-300 (LR $2{\times}10^{-6}$ omitted), $\Delta_{\text{tr}}$ (${-}1.3$ to ${-}5.0$\,pp) drives default OPD drops with non-significant $\Delta_{\cap}\in[{-}5.6,{+}4.8]$\,pp ($p_{\text{M}}\ge 0.078$), while \textsc{StrongConcise-4B OPD}'s ${-}3.0$\,pp drop stems from $\Delta_{\cap}$ (${-}5.0$\,pp).
Under one-sided NI ($H_0{:}\;\Delta{\le}{-}3.0$\,pp; Figure~\ref{fig:ood}, Table~\ref{tab:bootstrap_ood}), every \textbf{0.6B} thinking-OPD arm fails IFEval NI ($p_{\text{NI}}\ge \mOpdIfePniMin$, filtered $\mClFiltIfePni$, 1h/2h $\ge 0.693$; \texttt{8B/4B}$\to$\texttt{1.7B} pass unadjusted NI at $\mOpdSevEightPni/\mOpdSevFourPni$).
\textsc{SelfSup 0.6B} ($\stSelfBaseIDelta$\,pp) clears our marginal joint gate ($p_{\text{NI,H}}\stSelfBaseIPniH$, $p_{\text{W,NI,H}}\stSelfBaseIPwNIH$) and bounded Satterthwaite crossed-RE ($p_{\mathrm{WS,H}}{=}0.005$; $df{=}2$ $p\mSelfCrePni$, Holm $\mSelfCrePniH$, $\mathrm{SE}_{\mathrm{tot}}{=}\mSelfCreSeTot$\,pp).
\textsc{StrongConcise 4B} ($\stFourStrIDelta$\,pp, $p_{\text{NI,H}}\stFourStrIPniH$) clears single-seed FWER; \textsc{Budget 1.7B} ($\stBudSevBaseIDelta$\,pp, $p_{\text{NI,H}}\stBudSevBaseIPniH$) misses seed Holm ($p_{\text{W,NI}}\stBudSevBaseIPwNI$, $p_{\text{W,NI,H}}\stBudSevBaseIPwNIH$); zero RL arms clear ${-}1.8$\,pp IFBench jointly.

\paragraph{Disentangling \textsc{InstGate}, $A_{\mathrm{dead}}$, $L_{\min}$, $\alpha$, and $\gamma$.}
Table~\ref{tab:ablations} separates clean ablations (\textbf{IG}=No) from earlier $0.5$\,h Dolly-15k \citep{conover2023dolly} \textsc{InstGate} probes (\textbf{IG}=Yes), which cut GSM8K ($60.8\%$ vs.\ $72.6\%$) and IFEval ($48.2\%$ vs.\ $57.1\%$).
At $76$-step parity, full \textsc{Budget-GRPO} ($53.0\%$ MATH$@2\text{k}$), $A_{\mathrm{dead}}{=}0$ ($52.2\%$), and $L_{\min}{=}0$ ($52.8\%$) match within $0.8$\,pp ($p_{\text{H}}{=}1.00$), while $A_{\mathrm{dead}}{=}0$ gains $+3.4$\,pp GSM8K ($p_{\text{H}}{=}0.049$) and $+10.0$\,pp AMC23; we retire both guardrails. Dropping $\alpha$, $\gamma$, or adding \textsc{CrossMode} RKL cuts MATH$@2\text{k}$ by ${-}4.4$, ${-}3.8$, and ${-}12.4$\,pp.

% =============================================================================
\section{Related Work}

\noindent\textbf{OPD \& Reasoning Collapse.}
Reverse-KL OPD \citep{agarwal2024gkd,gu2024minillm} was extended by \textsc{SR-OPD} \citep{chen2026sropd}, \textsc{Relay-OPD} \citep{xu2026relayopd}, \textsc{EOPD} \citep{jin2026eopd}, and \textsc{TrOPD} \citep{xing2026tropd}.
\citet{li2026solving} noted \texttt{Qwen3} OPD non-stopping, \citet{kaur2026opsd} and \citet{peng2026thinkingcollapse} studied OPSD collapse, \textsc{OPSDC} \citep{sang2026opsdc} compressed CoTs via concise self-teachers, and \textsc{U-OPSD} \citep{li2026uopsd} lifted accuracy via majority-vote self-distillation; we isolate verbose-teacher contagion via hesitation and OOD spillover audits.

\noindent\textbf{Efficient \& Verifier-Free RL.}
Overthinking \citep{chen2025overthinking,sui2025stopoverthinking} motivated budget forcing \citep{muennighoff2025s1}, \textsc{O1-Pruner} \citep{luo2026o1pruner}, \citet{arora2025efficient}, \textsc{L1} \citep{aggarwal2025l1}, \textsc{ThinkPrune} \citep{hou2025thinkprune}, \textsc{Dr.\ GRPO} \citep{liu2025drgrpo}, \textsc{AnytimeReasoner} \citep{qi2025anytimereasoner}, \textsc{ALP} \citep{xiang2025alp}, \textsc{DLER} \citep{liu2025dler}, \textsc{GFPO} \citep{shrivastava2025gfpo}, \textsc{AdaptThink} \citep{zhang2025adaptthink}, \textsc{TTRL} \citep{zuo2025ttrl,wang2023selfconsistency}, and \textsc{EMPO} \citep{zhang2025empo}; we benchmark them symmetrically against OPD across scales and OOD suites.

% =============================================================================
\section{Conclusion}

We diagnosed \textbf{Overthinking Contagion Collapse} in short-horizon ($<12\%$ epoch), finite-budget ($1\text{k}$--$4\text{k}$) \texttt{Qwen3} OPD: verbose teachers halve closure hazards via a $3.97$--$4.63\times$ hesitation surge across divergences, shielding, sampling, forced closing, and \texttt{8B}$\to$\texttt{1.7B}.
Principal-stratum audits trace OOD IFEval drops to truncation spillover, while zero-teacher length-aware RL restores closure across scales and matches supervised accuracy label-free (\textsc{SelfSup}).
Under tight budgets, concise zero-teacher RL \citep{arora2025efficient} or budget forcing beats verbose-teacher OPD.

% =============================================================================
\section*{Limitations}

\begin{itemize}[leftmargin=*,itemsep=1pt,topsep=2pt]
    \item \textbf{Model Family \& Protocol Boundaries.} Native thinking-mode contagion is empirically established on \texttt{Qwen3} (\texttt{0.6B}--\texttt{8B}) English math post-training under token-level \textsc{Exact-RKL} from verbose ($40.2\%$--$70.6\%$ unclosed) thinking teachers (\texttt{Qwen2.5-7B}$\to$\texttt{1.5B} is a non-thinking-teacher format-dropping negative control). \textsc{Pure NoThink-4B} confounds teacher mode with post-\texttt{</think>} answer-only masking; an answer-zone-only Thinking-4B control, policy-gradient \texttt{pg\_rkl}, genuinely concise ($<10\%$ unclosed) thinking teachers, concise-prompted self-teachers \citep{sang2026opsdc}, non-Qwen native thinking families, and coding/multilingual domains remain untested.
    \item \textbf{Horizon, Multi-Seed Power \& Crossed-RE Variance.} All $1$\,h runs cover $<12\%$ of one epoch ($48$--$110$ steps; $2$\,h runs reach $155$--$213$ cumulative steps); multi-epoch $8\text{k}$--$16\text{k}$ OPD, \textsc{TrOPD} \citep{xing2026tropd}, \textsc{EOPD} \citep{jin2026eopd}, OOD \textsc{Forced-}\texttt{</think>} on $C_{\text{tr}}$, and multi-seed replicates of single-seed OPD and external RL controls remain for future work. With $n{=}3$ confirmation seeds ($df{=}2$), both seed-level Welch and crossed-random-effects tests have limited power on moderate contrasts (\textsc{SelfSup} vs.\ step-76 \textsc{NoLen} $p_{\text{W}}{=}0.052$; \textsc{SelfSup} IFEval NI crossed-RE Holm $p_{\text{H}}\mSelfCrePniH$). Holm FWER is controlled per benchmark/tier family rather than globally across all tests.
    \item \textbf{Baseline \& Trade-Off Boundaries.} \citet{arora2025efficient} Pareto-dominates our minimal diagnostic reference \textsc{Budget-GRPO} on GSM8K$+$MATH at both 0.6B and 1.7B (without multi-seed or \textsc{SelfSup} pairing), and \textsc{Budget-GRPO} trades $6.1$\,pp \textbf{CAcc} vs.\ \textsc{Vanilla-GRPO} on 0.6B; zero-training \textsc{Forced-}\texttt{</think>} beats 3-seed \textsc{Budget-GRPO} on 4/6 suites at 0.6B and 5/6 at 1.7B $@2\text{k}$, while \textsc{Base 1.7B NoThink} leads MATH$@4\text{k}$ ($68.8\%$ vs.\ $64.3\%$). Zero RL arms pass the joint gate at ${-}1.8$\,pp IFBench, and OOD spillover vanishes at 1.7B.
    \item \textbf{Greedy Drift \& Rollout Batching Regression.} Frozen Base 0.6B shows $2.0$\,pp MATH / $1.5$\,pp IFEval \texttt{bf16} greedy drift between 2k-cap and 4k-cap harnesses, and an inadvertent \texttt{chunk\_size=48$\to$32} regression in later 0.6B RL scripts slowed rollouts $1.57\times$ ($74$--$82$ vs.\ $48$--$50$ steps/h); single-seed contrasts within $\pm 2$\,pp should be interpreted cautiously.
\end{itemize}

% =============================================================================
\section*{Ethical Considerations}

All models (\texttt{Qwen3-0.6B/1.7B/4B/8B} and \texttt{Qwen2.5-1.5B/7B-Instruct}, Apache-2.0) and benchmarks (licenses in Appendix~\ref{app:hyper}) are public artifacts with no PII.
Eliminating teacher rollouts and trimming math tokens ($26.0\%$ on 0.6B, $12.2\%$ on 1.7B, $5.4\%$ on 4B across four math suites) lowers training and inference energy, though aggressive compression can reduce conditional accuracy under ample budgets.
Logged compute across all $\mNRuns$ unique audited runs is $\mTotAccH$\,Acc$\cdot$h ($\mTrainAccH$ training $+$ $\mEvalAccH$ evaluation $+$ $\mDiagAccH$ diagnostic evals, plus $\mDriftAccH$\,Acc$\cdot$h 2k-cap Base drift audit, $\mDedupAccH$\,Acc$\cdot$h deduplicated redundant Samp@4 eval, and $\mAbortAccH$\,Acc$\cdot$h aborted/legacy debug runs $= \mTotInclAllAccH$\,Acc$\cdot$h total; five interrupted partial GSM8K evals and legacy \nolinkurl{hazard_0p6b.json} had unlogged wall clocks and are explicitly flagged in \nolinkurl{master_audit.json}; Table~\ref{tab:cost}).
We provide a refactored reproduction package with $23$ passing real-PyTorch unit tests (covering \texttt{float64} multi-token $|S|{\ge}2$ excess-only simplex \textsc{Stop-Shield}, multi-token \texttt{</think>} subsequence parsing, \texttt{Qwen2.5} prompted-\texttt{<think>} wrapping, post-\texttt{</think>} answer-only masking, \texttt{@4096} forced closing with token accounting, 19-method CLI dispatch routing, log-space McNemar, non-negative crossed-RE + Satterthwaite stats, diagnostic CLI audits, and a lightweight GRPO optimizer step), bundled sanitized result JSONs, and SHA-256 checksums in the linked repository.
AI coding assistants were used solely for refactoring boilerplate and LaTeX checks; authors verified all claims and logs.

% =============================================================================
\bibliography{references}

% =============================================================================
\clearpage
\appendix

\section{Derivations, Simplex Shielding \& KL Notes}
\label{app:proofs}

\paragraph{Derivation of Diagnostic Identity~\ref{prop:contagion} \& Exposure-Pooled Operationalization.}
Fix prompt $x$ and stochastic policy $\pi$, and define $T = \inf\{t \ge 1 : y_t = \texttt{</think>} \land \texttt{<think>}\in y_{<t} \land \texttt{EOS}\notin y_{<t}\}$, with \texttt{EOS} before \texttt{</think>} entering an absorbing non-closure state ($h_\pi{=}0$, $T{=}\infty$).
Since $\{T > t\} \subseteq \{T \ge t\}$ and $S_\pi(t{-}1\mid x) > 0$, the chain rule gives $S_\pi(B\mid x) = \prod_{t=1}^{B} \Pr_\pi(T > t \mid T \ge t, x) = \prod_{t=1}^{B} (1 - \bar{h}_\pi(t\mid x))$.
By total expectation over surviving prefixes for fixed $x$, $\bar{h}_\pi(t\mid x) = \sum_{y_{<t}} p_\pi(y_{<t}\mid x, T{\ge}t)\, h_\pi(t\mid x, y_{<t})$; subtracting $\bar{h}_{\pi_0}(t\mid x)$ from $\bar{h}_{\pi_S}(t\mid x)$ and adding/subtracting $\sum_{y_{<t}} p_{\pi_0}(y_{<t}\mid x, T{\ge}t)\, h_{\pi_S}(t\mid x, y_{<t})$ gives Eq.~\eqref{eq:covshift}.
Strict closure assigns zero accuracy on $\{T > B\}$, hence $\mathrm{Acc}_\pi(B) = (1 - S_\pi(B))\,\mathrm{CAcc}_\pi(B) \le 1 - S_\pi(B)$.
Empirically, \nolinkurl{results/hazard_eq2_v8_200.json} operationalizes Eq.~\eqref{eq:covshift} descriptively as an exposure-pooled token occupancy average $\bar{h}^{\text{pool}}_\pi = \mathbb{E}_{(x,t)\sim\mu_\pi}[h_\pi(t\mid x,y_{<t})]$ across surviving $(x,t)$ on $200$ prompts ($\bar{h}^{\text{pool}}_{\pi_S} - \bar{h}^{\text{pool}}_{\pi_0} = \mathbb{E}_{\mu_{\pi_0}}[h_{\pi_S} - h_{\pi_0}] + (\mathbb{E}_{\mu_{\pi_S}}[h_{\pi_S}] - \mathbb{E}_{\mu_{\pi_0}}[h_{\pi_S}])$), where greedy syntactic boundary determinism yields $h_\pi \approx 1$ at closing boundaries and $\approx 10^{-8}$ elsewhere across both OPD and RL models (and on \textsc{StrongConcise-4B OPD} $T{=}0.6$, a small positive hazard gain of ${+}9.75{\times}10^{-6}$ decomposes as ${-}0.3\%$ direct / $100.3\%$ occupancy share).

\paragraph{Exact Multi-Token Excess-Only Probability-Simplex Stop-Shield ($|S|\ge 2$).}
Let $S = \{\texttt{</think>}, \texttt{EOS}\}$ and compute all projection steps in \texttt{float64} with $\epsilon{=}10^{-12}$.
Naive proportional scaling of $m(v) = \max(p_T(v), p_S(v))$ can violate $\tilde{p}_T(v) \ge p_S(v)$ when $\sum_{v\in S} m(v) > 1{-}\epsilon$ (e.g., $p_S{=}[0.70, 0.20, 0.05, 0.05]$, $p_T{=}[0.05, 0.80, 0.10, 0.05]$ yields $\sum m{=}1.50$, shrinking $\tilde{p}_T(0)$ to $0.4667{<}0.70$).
Instead, we preserve $p_S(v)$ intact and scale only the non-negative excess $e(v) = \max(0, p_T(v) - p_S(v))$:
{\small
\begin{align*}
\tilde{p}_T(v) &= p_S(v) + \lambda\, e(v) \quad (v \in S), \\
\lambda &=
\begin{cases}
0, & P_S{\ge}1{-}\epsilon, \\
1, & P_S{<}1{-}\epsilon \land E_S{=}0, \\
\min(1, (1{-}\epsilon{-}P_S)/E_S), & P_S{<}1{-}\epsilon \land E_S{>}0,
\end{cases}
\end{align*}
}
where $P_S = \sum_{u\in S} p_S(u)$, $E_S = \sum_{u\in S} e(u)$, and $\epsilon{=}10^{-12}$ reserves strictly positive complement mass $r = \max(0, 1 - \sum_{v\in S}\tilde{p}_T(v)) \ge \epsilon$ whenever $P_S < 1{-}\epsilon$ (preventing $\mathrm{KL}(p_S\|\tilde{p}_T){=}{+}\infty$ on overflow cases such as $P_S{=}0.90, E_S{=}0.60$).
Remaining mass $r$ is distributed proportionally over $v \notin S$ when $\sum_{v\notin S} p_T(v) > \epsilon$ (or uniformly over $v \notin S$ when $\sum_{v\notin S} p_T(v) \le \epsilon$, floored at $10^{-30}$ before $\log$ in \nolinkurl{rewards.py:167}), optimizing Reverse-KL against $\mathrm{sg}[\tilde{p}_T]$ so that for every $v\in S$, $\tilde{p}_T(v) \ge p_S(v) \implies \frac{\partial}{\partial z_S(v)}\mathrm{KL}(p_S\|\mathrm{sg}[\tilde{p}_T]) = p_S(v)\big(\log\frac{p_S(v)}{\tilde{p}_T(v)} - \mathrm{KL}\big) \le -p_S(v)\,\mathrm{KL} \le 0$ (strictly non-increasing loss on stop-token logits).

\paragraph{Proof of Remark~\ref{rem:floor} \& KL Off-Policy Note.}
Assume $\alpha{>}0$, $L_{\max}{>}L_{\min}$, $\sigma_r > 10^{-5}$ (\texttt{ddof=0}), and $A_i = \mathrm{clip}(z_i, {-}2, 2)$ where $z_i = (r_i{-}\bar{r})/(\sigma_r{+}10^{-6})$.
(1) For closed correct traces with $L_{\min} \le L_1 < L_2 \le L_{\max}$, $z_1 - z_2 = \frac{\alpha}{\sigma_r + 10^{-6}}\frac{L_2 - L_1}{L_{\max}-L_{\min}} > 0$.
Let $z_{(1)} \ge z_{(2)} \ge \dots \ge z_{(K)}$ be the sorted standardized scores ($\sum_{j=1}^K z_{(j)} = 0$, $\sum_{j=1}^K z_{(j)}^2 \le K$).
For $K{=}2$, $|z_i| < 1 < 2$ trivially so clipping is inactive.
For $3 \le K \le 9$, if $z_{(2)} > 0$, then $z_{(1)} + z_{(2)} \ge 2 z_{(2)}$; by Cauchy--Schwarz on the remaining $K{-}2 \ge 1$ coordinates, $\sum_{j=3}^K z_{(j)}^2 \ge \frac{(z_{(1)}+z_{(2)})^2}{K-2} \ge \frac{4 z_{(2)}^2}{K-2}$, so $K \ge z_{(1)}^2 + z_{(2)}^2 + \sum_{j=3}^K z_{(j)}^2 \ge 2 z_{(2)}^2 + \frac{4 z_{(2)}^2}{K-2} = \frac{2K}{K-2} z_{(2)}^2$, hence $z_{(2)} \le \sqrt{(K{-}2)/2}$.
By symmetry on $-z$, $z_{(K-1)} \ge -\sqrt{(K{-}2)/2}$.
For any $3 \le K \le 9$, $\sqrt{(K{-}2)/2} \le \sqrt{7/2} < 2$, so at most one extreme coordinate can saturate $\pm 2$; therefore $z_1 > z_2 \implies \mathrm{clip}(z_1, {-}2, 2) > \mathrm{clip}(z_2, {-}2, 2)$ holds \emph{unconditionally} for $2 \le K \le 9$ (including $K{=}4$ via Samuelson $|z_i| \le \sqrt{3} < 2$ and $K{=}6$ via $\sqrt{2} < 2$).
(2) For $L_1, L_2 \le L_{\min}$, $r(y_1) = r(y_2) = 1+\alpha \Rightarrow A_1 \equiv A_2$, although Eq.~\eqref{eq:grpo}'s $1/|y_i|$ normalization scales token gradients inversely with sequence length.
For unclipped $\Delta = \log \pi_0 - \log \pi_\theta$, $\nabla_\theta \widehat{d}_{\mathrm{KL}} = (1 - \pi_0/\pi_\theta)\nabla_\theta \log \pi_\theta$ matches Forward-KL gradient in on-policy expectation; under tempered nucleus rollouts ($T{=}0.8$, $\text{top\_p}{=}0.95$) and $\pm 10$ clipping, both $-A_i \log \pi_\theta$ and $\widehat{d}_{\mathrm{KL}}$ carry approximate off-policy bias.

\section{Hyperparameters, Adaptations \& Decontamination}
\label{app:hyper}

\TableHyperparams

Table~\ref{tab:hyper} is auto-generated from \nolinkurl{results/hyperparams_table.json}, reconciled directly against raw training logs.

\paragraph{Baseline Adaptation Details.}
To compare methods under matched $1.00$\,Acc$\cdot$h thinking-mode budgets, we document each adaptation explicitly.
\textsc{SR-OPD} \citep{chen2026sropd} filters mixed success/failure groups ($K{=}6$ on 0.6B; $K{=}4$ on 1.7B; reverting to up to two student trajectories \texttt{grps[:2]} if zero mixed groups occur) and selects the single highest-PDA failed trajectory per mixed group via $1/\sqrt{\text{len}}$-scaled progress hidden-state divergence for teacher Reverse-KL ($23.6\%$ of \textsc{Exact-RKL}'s teacher tokens in Table~\ref{tab:cost}).
\textsc{Relay-OPD} \citep{xu2026relayopd} uses a zero-verifier batched prefix-splice adaptation (\texttt{batch\_prompts=4}; $384$-token student draft, splicing at first reflection divergence or full draft if none, always appending a $96$-token teacher leg, KL-anchored $\beta_{\mathrm{KL}}{=}0.03$; processing $1.09$\,M teacher prefill and $42.2$\,k decode tokens, $3.74\%$ decoded).
On \texttt{1.7B} \textsc{Vanilla-GRPO}, skipped-group logging was instrumented on seed \texttt{3407} ($80.8\%$; $1/3$ seeds).
\textsc{StrongConcise-4B} continues $1$\,h 4B \textsc{Budget-GRPO} for $+1$\,h with stronger weights ($\alpha{=}0.90$, $\gamma{=}0.65$, $L_{\min}{=}64$, $\beta_{\mathrm{KL}}{=}0.02$, $\text{LR}{=}5{\times}10^{-6}$).
\textsc{Concise-4B SFT} collected $573$ verified traces over $97.4\%$ of its $1.0$\,h budget before updating ($2.6\%$); our refactored release sets \texttt{sft\_prep\_budget\_frac=0.80} by default so future reproductions cap prep at $80\%$.
\textsc{ThinkPrune} \citep{hou2025thinkprune} uses a single-stage $1024$-token cap, and \textsc{Dr.\ GRPO} \citep{liu2025drgrpo} uses a fixed $1/1536$ denominator with unnormalized group advantages.

\paragraph{Licenses.}
\texttt{Qwen3} (\texttt{0.6B}--\texttt{8B}) and \texttt{Qwen2.5} (\texttt{1.5B}, \texttt{7B} Instruct), Apache-2.0; GSM8K, MATH, IFEval (MIT / Apache-2.0); MinervaMath (OCWCourses, CC BY-NC-SA); IFBench (code Apache-2.0, dataset ODC-BY-1.0); AMC23 (public competition archive); Dolly-15k (CC BY-SA 3.0, historical \textsc{InstGate} probes only).

\paragraph{Decontamination Breakdown \& Clean-Subset Verification.}
Checking our $14{,}659$-item math pool against prompt bodies (logged in \nolinkurl{results/decontamination_audit.json}) confirms $0/2{,}972$ ($0.00\%$) exact matches across all six benchmarks and $0.00\%$ 13-gram overlap on Minerva-272, IFEval-541, and IFBench-300.
On GSM8K-1319, only $3/1319$ ($0.23\%$) hit 13-grams.
On MATH-500, $53/500$ ($10.60\%$) hit 13-grams ($8$ Asymptote \texttt{[asy]} macros, $45$ standard competition phrasing); removing all $53$ items leaves conclusions unchanged on $n{=}447$ (Base 0.6B $34.2\%$, \textsc{Exact-RKL} $13.9\%$, 3-seed \textsc{Budget-GRPO} $49.4\%$, \textsc{SelfSup} $49.1\%$; Base 1.7B $17.9\% \to$ \textsc{Budget-GRPO} $43.0\%$).
On AMC23-40, all $11/40$ ($27.50\%$) hits stem from standard AMC answer boilerplate; on $n{=}29$, Base 0.6B $13.8\% \to$ \textsc{Exact-RKL} $3.5\%$ / \textsc{Budget-GRPO} $23.0\%$ / \textsc{SelfSup} $19.5\%$, and Base 1.7B $3.5\% \to$ \textsc{Budget-GRPO} $16.1\%$.

\section{Reflection-Shift Probe \& Qualitative Traces}
\label{app:traces}

Table~\ref{tab:reflection_probe} summarizes our fixed-prefix pre-closing reflection-token probe across all $13$ audited checkpoints, separating the strictly closed Base prefix subset ($n{=}88$ on 0.6B; $n{=}61$ on 1.7B) from the remaining truncated prefixes ($n{=}112$ / $139$).
Below are verbatim excerpts on \texttt{math500\_133} (\emph{``In a convex quadrilateral, the largest angle is twice the smallest, and the other two are right angles. Find the largest angle''}, gold $= 120$) at $B{=}2048$:
\begin{itemize}[leftmargin=*,itemsep=0pt,topsep=1pt]
    \item \textbf{Base 0.6B} (closed, $933$ think tok, \textbf{correct}): solves $x{+}2x{+}90{+}90{=}360 \Rightarrow x{=}60$, verifies, closes \texttt{</think>}, outputs $\boxed{120}$.
    \item \textbf{Exact-RKL OPD (s42)} (\textbf{unclosed}, $2048$ think tok, \textbf{wrong}): finds $60,120,90,90$, then spirals: \emph{``Alternatively, maybe there's a case where the two right angles are not adjacent. For example, if the quadrilateral is a trapezoid? But a trapezoid has at least one pair of parallel sides...''}
    \item \textbf{Stop-Shield (Excess-f64, s42)} (\textbf{unclosed}, $2048$ think tok, \textbf{wrong}): derives $120^\circ$ (\emph{``Therefore, the answer is 120 degrees.''}), then spirals: \emph{``But let me check if there's any other possible configuration. For example, if the two right angles are not adjacent... Alternatively, maybe the problem is that the two''}
    \item \textbf{Budget-GRPO (s777)} ($420$ think tok) \& \textbf{SelfSup (s1024)} ($423$ think tok, both \textbf{correct}): solve $3x{+}180^\circ{=}360^\circ \Rightarrow 2x{=}120^\circ$, close \texttt{</think>}, output $\boxed{120}$.
\end{itemize}

\TableReflectionProbe

\section{Full Scoreboard, Ablations, Two-Tier Statistics \& Per-Seed Disclosure}
\label{app:ci}

Table~\ref{tab:main_full} reports the complete tri-budget scoreboard across all audited arms; Table~\ref{tab:ablations} reports step-disclosed single-seed reward ablations alongside historical \textsc{InstGate} probes; Tables~\ref{tab:bootstrap_math} and~\ref{tab:bootstrap_ood} report two-tier statistical inference with zero omitted family members (item-level paired bootstrap, sign-flip permutation $p_{\text{P}}$, exact McNemar $p_{\text{M}}$, and Holm $p_{\text{H}}$, alongside textbook unpaired seed-level Welch $t$-tests $p_{\text{W}}$ with $df_{\text{W}}$, seed-level Holm $p_{\text{W,H}}$, and our joint-significance gate).
Table~\ref{tab:seeds} reports every individual seed and auxiliary run; Table~\ref{tab:crossgen} reports the non-thinking-teacher \texttt{Qwen2.5} negative control.

\TableAblations
\TableMainScoreboardFull
\TableBootstrapMath
\TableBootstrapOOD
\TablePerSeed
\TableCrossGen

\section{Compute, Latency \& ARR C1 Environment}
\label{app:cost}

Table~\ref{tab:cost} audits wall-clock compute, token volume, and step-latency percentiles across training runs, with logged compute of $\mTotAccH$\,Acc$\cdot$h across all $\mNRuns$ unique audited runs ($+\mDriftAccH$\,Acc$\cdot$h 2k-cap Base drift-audit run $+\mDedupAccH$\,Acc$\cdot$h deduplicated redundant Samp@4 eval $+\mAbortAccH$\,Acc$\cdot$h aborted/legacy debug runs $= \mTotInclAllAccH$\,Acc$\cdot$h logged total; five interrupted partial GSM8K evals and legacy \nolinkurl{hazard_0p6b.json} had unlogged wall clocks and are explicitly flagged in \nolinkurl{master_audit.json}).
All experiments ran on a single high-memory data-center accelerator ($>80$\,GB device memory, \texttt{bf16}, \texttt{torch\_sdpa}; exact vendor/SKU omitted per double-blind anonymity policy) using Python 3.12.3, PyTorch 2.8.0, Transformers 4.52.4, SymPy 1.14.0, and NumPy 1.26.4 (machine-readable mirror in \nolinkurl{results/arr_c1_environment.json}).

\TableCostLedger

\end{document}